%% file: main.tex
\documentclass[10pt,letterpaper,twocolumn]{article}

\usepackage[textwidth=6.75in,textheight=9in,columnsep=0.25in,headheight=12pt,headsep=10pt,footskip=25pt]{geometry}
\usepackage{times}
\usepackage{fancyhdr}
\usepackage[authoryear,round]{natbib}
\usepackage{caption}
\setcitestyle{citesep={;},aysep={,},yysep={;}}

\usepackage{amssymb}
\input{math_commands.tex}

\usepackage{booktabs}
\usepackage{multirow}
\usepackage{tabularx}
\usepackage{array}
\usepackage{graphicx}
\usepackage{float}
\usepackage{url}
\usepackage{microtype}
\usepackage{xcolor}
\usepackage{hyperref}
\definecolor{mydarkblue}{rgb}{0,0.08,0.45}
\hypersetup{
  pdftitle={C3Splat: Causal Cross-View Compression for Feed-Forward 3D Gaussian Splatting},
  pdfauthor={Jiazhen Dong, Lei Liu},
  pdfsubject={Preprint},
  colorlinks=true,
  linkcolor=mydarkblue,
  citecolor=mydarkblue,
  urlcolor=mydarkblue
}

\title{\bfseries C$^3$Splat: Causal Cross-View Compression\\ for Feed-Forward 3D Gaussian Splatting}
\author{Jiazhen Dong \qquad Lei Liu \\[4pt]
Zhejiang University}
\date{\normalsize\textbf{Code:} \url{https://github.com/LeiLiu-s-Lab/C3Splat}}

\begin{document}

\maketitle

\begin{abstract}
Recent feed-forward 3D Gaussian Splatting (3DGS) compression methods achieve substantial rate-distortion gains over directly compressing large sets of unordered Gaussian primitives by coding multi-view intermediate features. However, these view-wise latent streams are still entropy-coded independently, underexploiting cross-view redundancy and its strong dependence on inter-view geometry. To address this, we introduce C$^3$Splat, a \textbf{C}ausal \textbf{C}ross-view \textbf{C}ompression framework for feed-forward 3DGS, in which each view's entropy model is conditioned on previously decoded views and decoder-available geometry. C$^3$Splat aligns decoded reference features to the current view using predicted depth and camera geometry, adaptively aggregates references according to spatial reliability, and combines the resulting cross-view condition with the existing single-view hierarchical prior to refine the probability distribution used for arithmetic coding. On the 8-view DL3DV-Benchmark, C$^3$Splat achieves a PSNR BD-rate of $-21.26\%$ over CodecSplat.
We further find that bitrate savings are strongly correlated with geometric view overlap and increase with the number of input views.
These results establish cross-view causal entropy modeling as an effective mechanism for exploiting cross-view redundancy toward more compact feed-forward 3DGS representations.
\end{abstract}

\section{Introduction}

Feed-forward 3D Gaussian Splatting (3DGS) reconstructs a renderable scene directly from posed images, avoiding the per-scene optimization required by conventional 3DGS~\citep{kerbl2023,charatan2024pixelsplat,chen2024mvsplat,xu2025depthsplat,zhang2024gslrm,xu2024grm}. However, efficient storage and transmission of the resulting 3D representations remain essential for large-scale deployment. Many 3DGS compression methods operate only after reconstruction, reducing an already formed set of irregular Gaussian primitives through pruning, quantization, or learned context models~\citep{lee2024compact,fan2024lightgaussian,chen2024hac,wang2024contextgs,chen2025hacpp,chen2025fcgs}. Recent methods~\citep{yu2026codecsplat,li2026fecosplat,choi2026mfgs} instead move compression inside the reconstruction pipeline and encode structured intermediate features.
However, cross-view statistical dependencies remain largely underexploited in their entropy models.

\begin{figure}[t]
  \centering
  \includegraphics[width=\columnwidth]{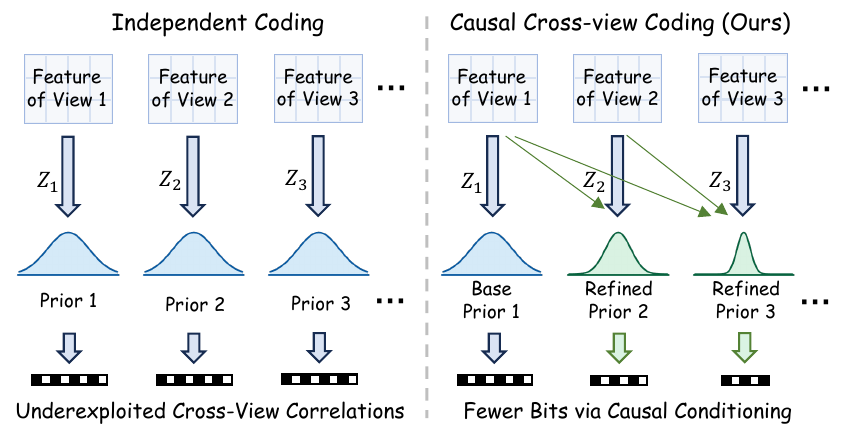}
  \caption{Independent and causal cross-view entropy coding. CodecSplat codes each view's latents $Z_i$ independently. C$^3$Splat uses the base prior for the first view and refines subsequent priors using previously decoded features (green arrows) to exploit shared scene content. The distributions and bitstreams are schematic.}
  \label{fig:intro}
\end{figure}

In CodecSplat~\citep{yu2026codecsplat}, view-wise intermediate features are compressed into latent representations that may retain cross-view redundancy because they describe the same 3D scene, even after multi-view interaction in the reconstruction backbone.
As illustrated in Figure~\ref{fig:intro}, once a view has been decoded, its reconstructed feature and predicted depth, together with known camera parameters, can provide side information for later views.
Therefore, the central question is whether and how such residual cross-view dependencies can be exploited to improve entropy modeling of the view-wise latents used for Gaussian prediction. Unlike stereo and multi-view image compression~\citep{liu2019dsic,deng2021hesic,zhai2022dispsic,wodlinger2024ecsic,jabbireddy2024vemic}, which aims to reconstruct the input views, our setting compresses intermediate latents that jointly determine a renderable 3D representation, with distortion evaluated on rendered novel views.

Exploiting such cross-view dependencies, however, poses several challenges.
The current view's feature and depth are unavailable before entropy decoding, so cross-view conditions should be constructed from previously decoded reference features, their predicted depths, and camera parameters available at both codec endpoints.
Furthermore, occlusions, out-of-bound projections, and depth estimation errors lead to spatially varying reference reliability.
These challenges call for a causal entropy model that effectively exploits the available cross-view and within-view information to estimate more accurate probability distributions over the latents of the current input view.

To address these challenges, we introduce C$^3$Splat, a \textbf{C}ausal \textbf{C}ross-view \textbf{C}ompression framework for Gaussian Splatting that formulates feature compression in feed-forward 3DGS as a cross-view causal entropy modeling problem.
As illustrated in Figure~\ref{fig:intro} (right), C$^3$Splat encodes multi-view features in a deterministic causal order, conditioning the entropy model of each view on previously decoded views and decoder-available metadata.
Geometry-aligned learned multi-reference aggregation aligns and combines reference features according to their spatially varying reliability.
Prior-aware cross-view refinement integrates the aggregated evidence with the hierarchical within-view prior to improve mean--scale probability estimation.
A coder-aligned parameterization further enables consistent probability-table construction at both codec endpoints for deterministic arithmetic coding.
Experiments on DL3DV and RE10K demonstrate superior rate--distortion performance over CodecSplat and its variants incorporating cross-view entropy modeling techniques adapted from multi-view image compression~\citep{wodlinger2024ecsic,jabbireddy2024vemic}.
Entropy-only adaptation isolates the gains from cross-view probability modeling, while further analyses reveal their dependence on geometric overlap and the number of input views.

To summarize, our main contributions are:
\begin{itemize}
    \item We formulate feed-forward 3DGS feature compression as a cross-view causal entropy modeling problem, exploiting residual cross-view dependencies without transmitting additional geometric information.

    \item We propose geometry-aligned multi-reference aggregation and prior-aware cross-view entropy refinement, enabling effective and decoder-consistent probability modeling.

    \item We demonstrate substantial rate--distortion improvements and empirically characterize the relationship between compression gains, geometric overlap, and the number of input views.
\end{itemize}

\section{Related Work}
\subsection{Feed-Forward 3D Gaussian Splatting}

Feed-forward 3DGS replaces per-scene optimization with direct Gaussian prediction from input images~\citep{szymanowicz2024splatter,charatan2024pixelsplat}.
To improve reconstruction quality, a line of research exploits multi-view geometric correspondence and depth cues~\citep{chen2024mvsplat,liu2024mvsgaussian,xu2025depthsplat}, while another leverages Transformer architectures to capture cross-view feature dependencies~\citep{zhang2024gslrm,xu2024grm}.
Subsequent efforts extend the reconstruction capabilities to more input views and larger scenes~\citep{chen2025longlrm,kang2026ilrm}, as well as scenarios without known camera poses~\citep{ye2025noposplat}.
Recent studies further improve representational and computational efficiency by reducing redundancy in Gaussian primitives and multi-view feature tokens~\citep{ye2026anchor3dgs,hu2026crosspressor}.

\subsection{3D Gaussian Splatting Compression}

Existing 3DGS compression methods primarily operate at the level of Gaussian primitives or anchors, reducing representational redundancy through pruning, quantization, generalizable coding, and training-free compression~\citep{lee2024compact,fan2024lightgaussian,chen2025fcgs,song2026tinysplat}, and exploiting statistical redundancy through spatial, hierarchical, and causal context modeling~\citep{chen2024hac,wang2024contextgs,chen2025hacpp,yu2026cosa,zhang2026crpgs}.
Scene-level latent coding~\citep{pentapati2026splattok} offers an alternative to explicit Gaussian attribute compression.
In contrast, recent feed-forward compression methods encode intermediate features before Gaussian generation, leveraging hierarchical latent coding, generative decoding, reconstruction feedback, and joint rate--distortion optimization~\citep{yu2026codecsplat,hu2026gensplatcodec,li2026fecosplat,choi2026mfgs}.
Unlike existing feed-forward compression methods, C$^3$Splat explicitly targets residual cross-view statistical dependencies through geometry-aware causal entropy modeling.

\subsection{Multi-View Image Compression}

Inter-view redundancy has been extensively exploited in stereo and multi-view image compression through feature alignment~\citep{liu2019dsic,deng2021hesic,wodlinger2022sasic,zhai2022dispsic,huang2025lmvic}, decoder-side information and distributed coding~\citep{ayzik2020deep,zhang2023ldmic,huang2023learned}, and cross-view attention and context modeling~\citep{wodlinger2024ecsic,jabbireddy2024vemic,liu2024bisic,zhang2025camsic}.
Similar principles have also been explored in learned video compression through conditional entropy modeling~\citep{liu2020conditional}.
While these techniques provide valuable insights into cross-view redundancy modeling, feed-forward 3DGS compression differs in both the nature of its intermediate representations and the availability of camera metadata, which provides explicit geometric cues for exploiting cross-view dependencies.

\section{Preliminaries}
\label{sec:preliminary}

\subsection{Feature Compression in CodecSplat}
\label{sec:prelim_ff3dgs}

Given $N$ posed context views $\mathcal{C}$, the DepthSplat-style FF3DGS backbone~\citep{xu2025depthsplat} combines image and cross-view matching features, encoder-side depth, and depth matching-probability features into dense, view-aligned Gaussian-generation features.
We omit the view index throughout this subsection and denote the feature of a representative view by $F_g$.
CodecSplat's pre-codec refiner~\citep{yu2026codecsplat} applies depth-guided multi-view interaction to obtain $F_c$.
Its per-view codec path is
$F_g\rightarrow F_c\rightarrow\widetilde Z\rightarrow Z\rightarrow\hat F_c$.
The analysis transform maps $F_c$ to the pre-quantization latent $\widetilde Z$, quantization yields symbols $Z=Q(\widetilde Z)$ for entropy coding, and the synthesis transform reconstructs $\hat F_c$.
As illustrated in Figure~\ref{fig:intro} (left), CodecSplat entropy-codes the latents of each view independently without conditioning on other decoded views.
Applying this path to all context views produces the reconstructed features used for codec-side depth prediction, post-codec refinement, Gaussian parameter prediction, and 2D-to-3D mapping to obtain $\hat{\mathcal G}$.
The scene bitstream packs compressed camera metadata and one feature stream of $Z$ per context view.
Appendix~\ref{app:codecsplat} provides a detailed account of CodecSplat's design, reconstruction pipeline, and training objectives.

\subsection{Hierarchical VAE}
\label{sec:prelim_hvae}

Hierarchical and contextual priors are widely used in learned compression to capture dependencies among quantized latents and improve entropy modeling~\citep{balle2018variational,minnen2018joint}.
We next summarize the hierarchical VAE used by CodecSplat. Each quantized latent $Z$ is organized into $L$ latent levels,
$Z=\{Z^\ell\}_{\ell=0}^{L-1}$,
ordered from coarse to fine. Following quantized hierarchical VAEs~\citep{duan2022qhvae}, decoding proceeds sequentially: before decoding level $\ell$, the previously decoded coarser latents $Z^{<\ell}$ are summarized by a synthesis state $h^\ell$. The hierarchical prior therefore factorizes as
\begin{equation}
p_0
\left(
Z
\mid e_\lambda
\right)
=
\prod_{\ell=0}^{L-1}
p_0
\left(
Z^\ell
\mid
h^\ell,
e_\lambda
\right),
\label{eq:hierarchical_prior}
\end{equation}
where $e_\lambda$ denotes the rate-control embedding. At level $\ell$, the prior network $P_0^\ell$ maps $(h^\ell,e_\lambda)$ to the mean and raw-scale parameters $(\mu_0^\ell,\rho_0^\ell)$ of the entropy model for $Z^\ell$. After $Z^\ell$ is decoded, it updates the synthesis state for the next finer level, and the final synthesis state reconstructs the feature. This coarse-to-fine factorization captures dependencies across latent scales while retaining sequential entropy decoding.

\section{Method}

\begin{figure*}[t]
  \centering
  \includegraphics[width=\textwidth]{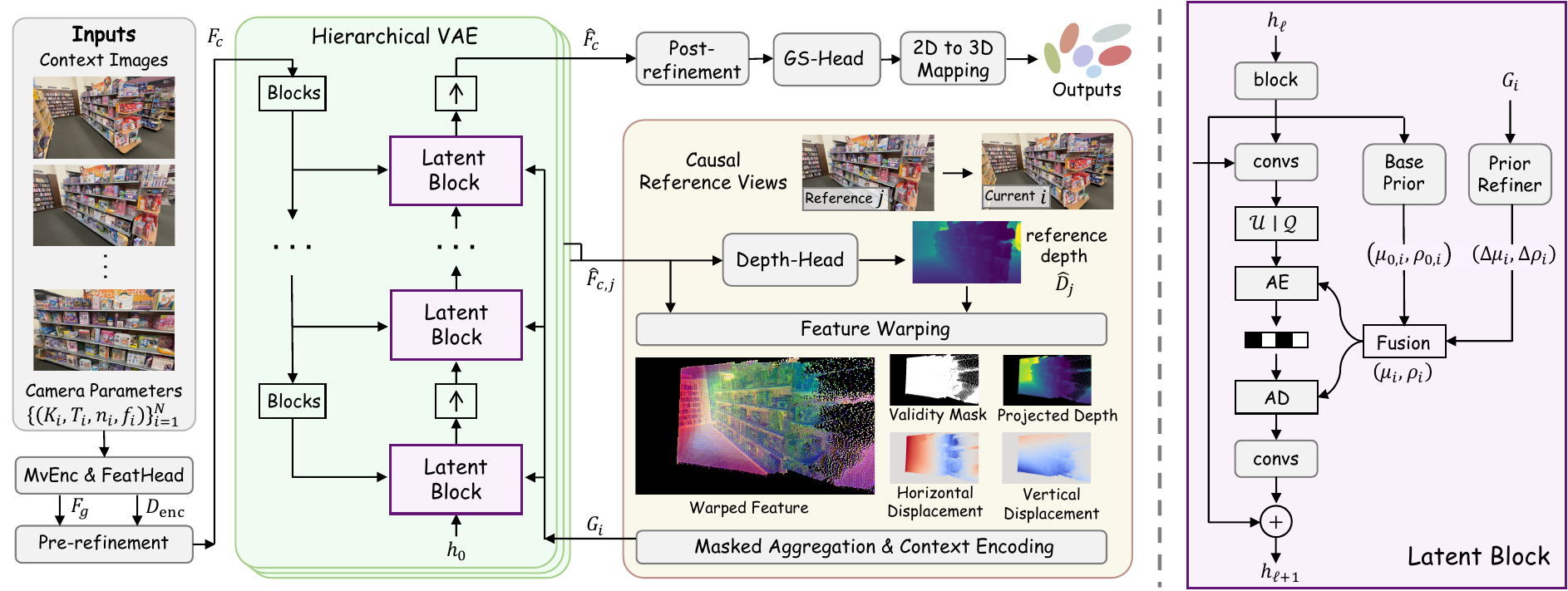}
\caption{
Overview of C$^3$Splat.
The hierarchical VAE compresses view-aligned features $F_c$ for subsequent Gaussian prediction.
For each causal reference $j$, its decoded feature $\hat F_{c,j}$ is forward-splatted into the current input view $i$ using its predicted depth $\hat D_j$ and camera geometry. Warped features and projection descriptors (validity mask, projected depth, and horizontal and vertical displacements) guide learned, validity-masked aggregation. Context encoding then maps the aggregated feature to multi-scale conditions $G_i$.
The right inset shows a latent block whose prior refiner uses the base prior parameters and the corresponding cross-view condition to predict residual corrections. The fused parameters $(\mu_i,\rho_i)$ determine the distribution shared by arithmetic encoding (AE) and decoding (AD).
}
  \label{fig:pipeline}
\end{figure*}

\subsection{Overview}
\label{sec:overview}

Figure~\ref{fig:pipeline} illustrates the overall pipeline of C$^3$Splat, highlighting its cross-view causal entropy modeling. Given $N$ posed input views, the backbone and pre-codec refiner produce view-aligned features $\{F_{c,i}\}_{i=1}^{N}$. The feature codec maps each feature to hierarchical quantized latents $Z_i=\{Z_i^\ell\}_{\ell=0}^{L-1}$. C$^3$Splat codes these latents in a deterministic view order $\pi=(\pi_1,\ldots,\pi_N)$. The first view uses the original single-view prior. For each subsequent view $i=\pi_t$, the entropy model also uses information from previously decoded views $\mathcal H_i=\{\pi_1,\ldots,\pi_{t-1}\}$.

For each decoded reference view $j$, the decoder reconstructs the feature $\hat F_{c,j}$ and predicts its depth $\hat D_j$ from that feature. As shown in the middle of Figure~\ref{fig:pipeline}, the reference features are forward-splatted into the current view using their predicted depths and the camera geometry. This alignment uses only reference-view depth, which is available before the current view is decoded. The aligned features are aggregated with spatially varying learned weights to account for differences in visibility, overlap, and depth accuracy. A condition encoder maps the aggregated feature to multi-scale cross-view conditions $G_i=\{G_i^\ell\}_{\ell=0}^{L-1}$. After decoding view $i$, its reconstructed feature and predicted depth are added to the reference history. Section~\ref{sec:aggregation} describes the alignment and aggregation.

The right inset of Figure~\ref{fig:pipeline} shows how these conditions refine the hierarchical prior. At latent level $\ell$, the synthesis state $h_i^\ell$ summarizes the decoded coarser latents $Z_i^{<\ell}$. The base prior takes this state and the rate-control embedding $e_\lambda$ as inputs to predict the mean and raw-scale parameters $(\mu_{0,i}^\ell,\rho_{0,i}^\ell)$. A prior-aware refinement network uses these parameters and $G_i^\ell$ to predict residual corrections for arithmetic coding. The cross-view path changes the entropy-model parameters; the current view's synthesis transform reconstructs its feature from the decoded latents. Conditioning on camera metadata, omitted below for brevity, the joint latent distribution factorizes as
\begin{equation}
\begin{aligned}
&p_{\mathrm{C^3}}(Z_{1:N}\mid e_\lambda)=
\prod_{\ell=0}^{L-1}
p_0\!\left(
Z_{\pi_1}^{\ell}
\mid h_{\pi_1}^{\ell},e_\lambda
\right)\\
&\quad\times
\prod_{t=2}^{N}\prod_{\ell=0}^{L-1}
p_{\mathrm{C^3}}\!\left(
Z_{\pi_t}^{\ell}
\mid h_{\pi_t}^{\ell},G_{\pi_t}^{\ell},e_\lambda
\right).
\end{aligned}
\label{eq:causal_joint}
\end{equation}
The encoder and decoder construct the same view order and cross-view conditions from decoded features, predicted depths, and camera metadata already present in the bitstream. No reference graph or additional depth information needs to be transmitted. Sections~\ref{sec:refinement} and~\ref{sec:causal} describe prior refinement and causal coding, respectively.

For a fixed quantized latent representation, the ideal rate reduction has a simple information-theoretic interpretation. Omitting view and level indices, let $Z$ denote the current latent, $C$ its single-view hierarchical context together with the rate-control embedding and camera metadata, and $G$ its cross-view condition. Under exact probability modeling,
\begin{equation}
\Delta R_{\mathrm{ideal}}
= H(Z\mid C)-H(Z\mid C,G)
= I(Z;G\mid C)\ge 0.
\label{eq:conditional_mi}
\end{equation}
This quantity measures the information that decoded references provide about $Z$ beyond the context $C$. The learned entropy model approximates these conditional distributions, so the identity describes the available coding opportunity without guaranteeing a reduction in actual bitstream length.

\subsection{Geometry-Aligned Learned Multi-Reference Aggregation}
\label{sec:aggregation}

Features from different camera views are not pixel-wise aligned, so directly conditioning the current view's entropy model on historical features or latents may associate the same image location with different 3D content. We therefore explicitly align each decoded reference to the current view. For the current view $i=\pi_t$ with decoded history $\mathcal H_i=\{\pi_1,\ldots,\pi_{t-1}\}$, let $\hat F_{c,j}$ and $\hat D_j$ denote the reconstructed feature and predicted depth of reference $j\in\mathcal H_i$. Using camera intrinsics $K_j,K_i$ and camera extrinsics $T_j,T_i$, we compute the relative projection geometry $d_{j\rightarrow i}=\mathcal G(K_j,T_j,K_i,T_i)$ and forward-splat the decoded feature into the current view,
$W_{j\rightarrow i}=\mathcal W(\hat F_{c,j},\hat D_j,d_{j\rightarrow i})$.
We use forward splatting because it does not require depth from the current view. All required inputs—the reconstructed reference feature, reference-view depth, and camera parameters—are available at both codec endpoints. Following CodecSplat~\citep{yu2026codecsplat}, projected source features are distributed to neighboring pixels in the current view with bilinear weights. When multiple source points project to the same location in the current view, their contributions are further weighted by $\exp(-d/\tau)$ according to depth projected into the current view $d$, favoring nearer surfaces and suppressing occluded or conflicting projections.

Geometric alignment alone does not make all references equally informative. Their reliability varies spatially due to occlusion, out-of-bound projections, depth errors, and view-dependent appearance changes. For each aligned reference, we therefore construct a local geometry descriptor $R_{j\rightarrow i}$ containing projection validity, normalized image-plane displacement, and depth projected into the current view, with $M_{j\rightarrow i}$ denoting the corresponding validity mask. A lightweight scoring network shared across references predicts a per-pixel reliability score
$s_{j,i}(u)=S(W_{j\rightarrow i}(u),R_{j\rightarrow i}(u))$
from both warped appearance and projection geometry. These scores are normalized across the available history using a validity-masked softmax:
\begin{equation}
\begin{aligned}
&\alpha_{j,i}(u)=\\
&
\begin{cases}
\displaystyle
\frac{
M_{j\rightarrow i}(u)\exp(s_{j,i}(u))
}{
\sum_{k\in\mathcal H_i}
M_{k\rightarrow i}(u)\exp(s_{k,i}(u))
},
&
\begin{gathered}
\text{if }\\
\sum_{k\in\mathcal H_i}M_{k\rightarrow i}(u)>0,
\end{gathered}
\\[6pt]
0,
&
\text{otherwise.}
\end{cases}\end{aligned}
\label{eq:softmax}
\end{equation}
Thus, invalid references receive zero weight, while valid references compete independently at each spatial location according to their predicted reliability. A single valid reference naturally reduces the formulation to single-reference conditioning.

The aligned references are then combined as
\begin{equation}
W_i(u)
=
\sum_{j\in\mathcal H_i}
\alpha_{j,i}(u)W_{j\rightarrow i}(u).
\label{eq:weighted_mean}
\end{equation}
The aggregated feature $W_i$ is passed through the condition encoder to produce multi-scale conditions $G_i=\{G_i^\ell\}_{\ell=0}^{L-1}=E_c(W_i)$. The scoring network is initialized to produce uniform weights over valid references, making the initial aggregation equivalent to valid-mask averaging.

By aggregating references before encoding, we run $E_c$ once per input view with at least one reference, reducing the number of calls from $\mathcal O(N^2)$ to $\mathcal O(N)$ for $N$ input views. Geometric alignment still processes all $N(N-1)/2$ causal view pairs (Appendix~\ref{sec:complexity}).

\subsection{Prior-Aware Cross-View Refinement}
\label{sec:refinement}

After multi-reference aggregation and condition encoding, $G_i^\ell$ provides geometry-aligned cross-view evidence for latent level $\ell$. Since the usefulness of this evidence depends on what has already been captured by the single-view hierarchical prior, we refine the base distribution rather than predicting a new distribution from $G_i^\ell$ alone. The following formulation applies independently to each latent level; we omit $\ell$ for clarity. Given hierarchical state $h_i$, the base prior $P_0$ predicts the initial parameters, and a level-specific network $R$ refines them through residual corrections:
\begin{equation}
\begin{aligned}
(\mu_{0,i},\rho_{0,i}) &= P_0(h_i,e_\lambda),\\
(\Delta\mu_i,\Delta\rho_i) &= R(G_i,\mu_{0,i},\rho_{0,i}),\\
(\mu_i,\rho_i) &= (\mu_{0,i},\rho_{0,i})+(\Delta\mu_i,\Delta\rho_i).
\end{aligned}
\label{eq:prior_refinement}
\end{equation}
Thus, the cross-view condition complements the existing hierarchical prior by refining its predicted distribution center and uncertainty.

The cross-view path modifies only the entropy model; the current view's posterior, synthesis transform, and reconstructed latent representation remain unchanged. The refined parameters are converted to the mean and scale indices required by the arithmetic coder using the same deterministic quantization and CDF construction at both encoder and decoder. Detailed parameter transforms, CDF construction, and network configurations are provided in Appendices~\ref{app:coder} and~\ref{app:architecture}.

\subsection{Causal Ordering and Bitstream}
\label{sec:causal}

\paragraph{Deterministic causal order}
C$^3$Splat must recover the same view order at both codec endpoints without transmitting a reference graph. Letting $t_i$ denote camera center $i$, the camera medoid $\pi_1=\arg\min_i\sum_j\|t_i-t_j\|_2$ is chosen as the first view, coded independently, and used as the first reference. For every remaining view, its minimum camera-center distance to the decoded set is computed, and the next view is selected by a deterministic greedy nearest-set rule. Both the medoid and subsequent selections break ties by the smaller original view index, allowing the encoder and decoder to reconstruct the same $\pi$ from camera parameters already present in the bitstream. Selecting views near the decoded set progressively expands the visible region available to subsequent views, while learned aggregation suppresses unreliable warps and combines complementary history.

\paragraph{Bitstream organization}
The complete scene bitstream packs camera metadata followed by causally ordered view streams: $B=\operatorname{Pack}(B_{\mathrm{cam}},B_{\pi_1},\ldots,B_{\pi_N})$, where $B_{\mathrm{cam}}$ contains the image shape, view count, camera intrinsics, camera extrinsics, and near/far bounds. The decoder reconstructs the order and decodes each stream in turn; each decoded feature $\hat F_c$ and predicted depth $\hat D$ then enter the history for subsequent views.
Appendix~\ref{app:bitstream} gives the complete causal encoding procedure and scene bitstream layout.

\subsection{Training Objectives}
\label{sec:optimization}

\paragraph{Stage~1: Entropy-only adaptation.}
Starting from the corresponding pretrained CodecSplat checkpoint, this stage optimizes only the newly introduced cross-view conditioning and entropy-modeling modules for the estimated rate of quantized latents. The pretrained reconstruction path is frozen, so the quantized latent representation and reconstruction lattice remain unchanged. The objective is
\begin{equation}
\label{eq:loss}
\mathcal L
=
\mathcal R
=
\sum_{i,\ell,u}
-
\log_2
p
\left(
Z_i^\ell(u)
\mid
h_i^\ell(u),
G_i^\ell,
e_\lambda
\right),
\end{equation}
where $u$ indexes spatial and channel positions in latent tensor $\ell$, $h_i^\ell(u)$ is the hierarchical state used to produce the single-view base prior, $G_i^\ell$ is the aligned cross-view condition, and $e_\lambda$ is the rate-control embedding. This objective directly improves mean--scale prediction for the symbols being coded.

\paragraph{Stage~2: Rate-distortion joint finetuning.}
Starting from the entropy-only model, the codec, reconstruction-related modules, and cross-view entropy model are jointly finetuned under a rate--distortion objective:
\begin{equation}
\label{eq:stage2_loss}
\begin{aligned}
&\mathcal L_{\mathrm{stage2}}(\lambda)=
\frac{\lambda}{\lambda_{\max}}
\bigl[
\mathcal D_{\mathrm{render}}
\left(\hat{\mathbf Y}_t,\mathbf Y_t\right)\\
&\quad +
\gamma\mathcal D_{\mathrm{codec\text{-}depth}}
\bigr]
+
\beta\mathcal R,
\end{aligned}
\end{equation}
where $\hat{\mathbf Y}_t=\operatorname{Render}(\hat{\mathcal G},K_t,T_t)$ is the target view rendered from decoded Gaussians, $\mathcal D_{\mathrm{render}}$ combines RGB MSE and weighted LPIPS, $\mathcal D_{\mathrm{codec\text{-}depth}}$ is normalized inverse-depth $\ell_1$ loss against an encoder-side depth teacher, and $\mathcal R$ is the estimated latent rate from \eqref{eq:loss}. The objective jointly adapts probability modeling and reconstruction to quantization error.

\section{Experiments}

\subsection{Experimental Setup}

\paragraph{Datasets and metrics.}
C$^3$Splat is evaluated on DL3DV~\citep{ling2024dl3dv} and RealEstate10K (RE10K)~\citep{zhou2018stereo}, following the CodecSplat~\citep{yu2026codecsplat} protocol. DL3DV-Benchmark contains 140 scenes and we follow the ReSplat~\citep{xu2025resplat} 8-input-view benchmark protocol at $256\times448$ resolution. For RE10K, the benchmark contains 6,474 valid test scenes and we use the common 2-input-view protocol at $256\times256$ resolution~\citep{xu2025depthsplat,xu2025resplat}. All methods share the same scene splits, context views, and target views. We report PSNR, SSIM, and LPIPS on rendered target views and measure storage by the arithmetic bitstream length. Following \citet{herglotz2024bjontegaard}, we compute PSNR BD-rate using piecewise cubic Hermite interpolation (PCHIP)~\citep{fritsch1984method} of log-rate as a function of PSNR, integrating over the common PSNR interval of the two rate--distortion curves without extrapolation.

\paragraph{Training setup.}
We train on 10,001 DL3DV scenes and 66,033 RE10K scenes. Within random temporal windows, DL3DV uses eight context frames selected by farthest-point sampling over camera centers and six targets sampled without replacement. RE10K uses the two window endpoints as context and four targets sampled with replacement. All views are jointly flipped horizontally with probability $0.5$, with corresponding changes to camera extrinsics.
The two stages in Sec.~\ref{sec:optimization} use peak learning rates of $10^{-4}$ and $10^{-6}$, respectively. We use 20,000 optimizer steps for Stage~1 and a 5,000-step training schedule for Stage~2. We set $\lambda_{\max}=1024$ and, for DL3DV, use $\gamma=0.1$, $\beta=10^{-4}$, and an LPIPS weight of $0.05$.
During training, each scene shares one $\lambda$ sampled from $[16,1024]$, uniformly in $\lambda^{1/3}$. We evaluate at seven fixed operating points, $\lambda \in \{16, 32, 64, 128, 256, 512, 1024\}$.

\paragraph{Baselines and rate accounting.}
We compare against CodecSplat and the Gaussian-output baselines reported with it~\citep{yu2026codecsplat}, which pair DepthSplat or ReSplat with FCGS~\citep{chen2025fcgs}, gsplat PNG Compression~\citep{ye2025gsplat}, or SOGS~\citep{morgenstern2024sogs}. We additionally adapt two cross-view entropy-conditioning baselines to CodecSplat while retaining its reconstruction pipeline: epipolar attention~\citep{wodlinger2024ecsic} over decoded reference features, and VEMIC attention~\citep{jabbireddy2024vemic} over decoded historical latents. Appendices~\ref{app:epipolar} and~\ref{app:vemic} detail their architectures and causal decoding procedures.

\subsection{Main Rate-Distortion Results}

\begin{figure*}
  \centering
  \includegraphics[width=\linewidth]{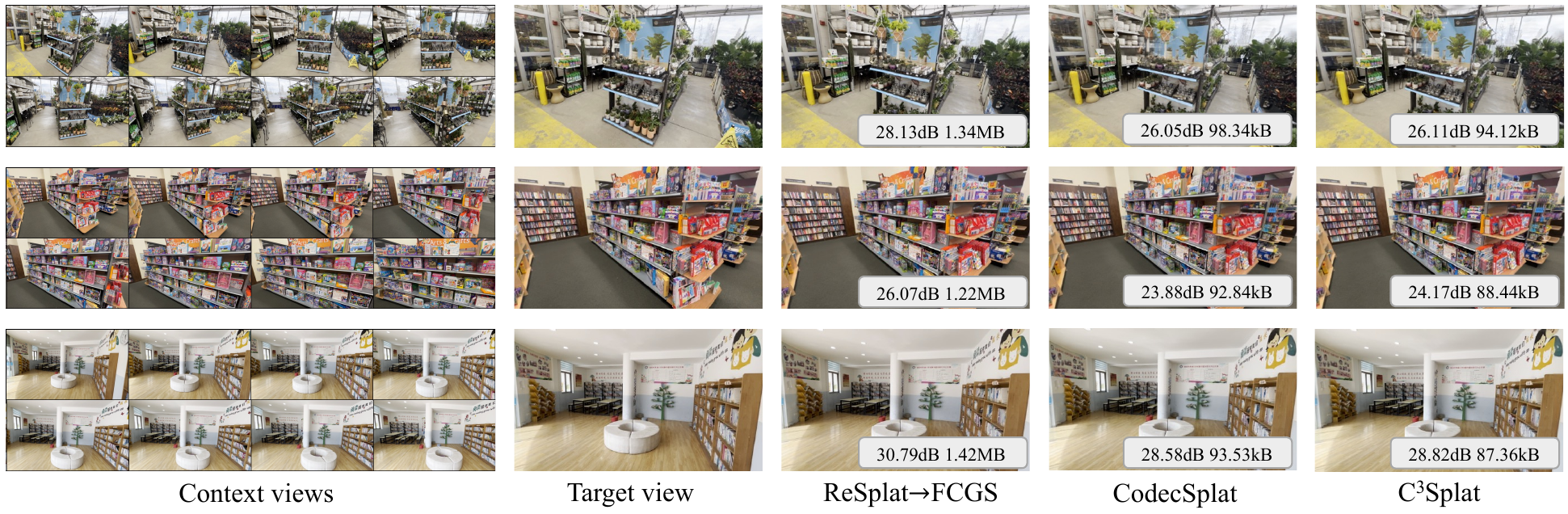}
  \caption{Qualitative and quantitative comparison on DL3DV. Each row shows context views, target view, and renderings from ReSplat$\rightarrow$FCGS, CodecSplat, and C$^3$Splat. PSNR and total bitstream size are shown in each result.}
  \label{fig:qualitative_dl3dv}
\end{figure*}

\begin{figure*}
  \centering
  \includegraphics[width=\linewidth]{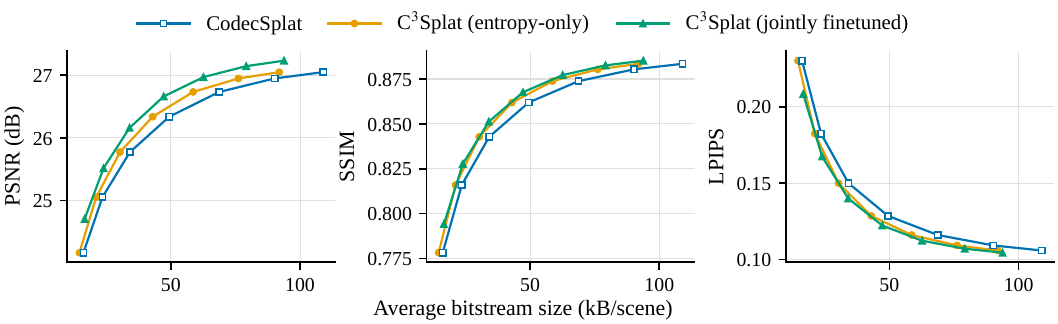}
  \caption{Rate--distortion curves on DL3DV. Entropy-only adaptation lowers rate without changing reconstruction metrics, while subsequent rate--distortion joint finetuning further improves the overall trade-off.}
  \label{fig:rd_dl3dv}
\end{figure*}

Table~\ref{tab:main-results} compares C$^3$Splat against CodecSplat and Gaussian-output compression baselines at representative operating points, while Appendix~\ref{app:complete_rd} reports all evaluated variable-rate points. C$^3$Splat provides substantially higher storage efficiency than pipelines that combine DepthSplat or ReSplat with a separate 3DGS compressor. Figure~\ref{fig:qualitative_dl3dv} illustrates the storage advantage over ReSplat→FCGS and the improved rate–distortion trade-off over CodecSplat. We evaluate C$^3$Splat at both stages of our two-stage training procedure: entropy-only adaptation and subsequent rate--distortion joint finetuning. Figure~\ref{fig:rd_dl3dv} compares the rate--distortion curves on DL3DV using average arithmetic bitstream length. Entropy-only adaptation consistently reduces the total bitstream size while preserving exactly the same reconstruction metrics as CodecSplat. Subsequent joint finetuning further improves the overall rate--distortion trade-off, yielding PSNR BD-rates of $-21.26\%$ on DL3DV and $-3.68\%$ on RE10K relative to CodecSplat. On RE10K, this overall gain reflects higher reconstruction quality at a modest increase in rate.

These rate--distortion gains come at the cost of longer encoding and decoding times. On DL3DV with eight input views and $\lambda=256$, C$^3$Splat takes 1.018\,s to encode and 0.806\,s to decode a scene on a single RTX 4090, compared with 0.507\,s and 0.361\,s, respectively, for CodecSplat. Peak GPU memory usage remains close to that of CodecSplat for both encoding and decoding (Appendix~\ref{app:deployment}).

\begin{table*}
  \centering
  \small
  \caption{Quantitative comparison on DL3DV and RE10K scenes at two representative learned-codec operating points, with Gaussian-output baselines included for context. Rates are average total bitstream sizes per scene.}
  \label{tab:main-results}
  \setlength{\tabcolsep}{2pt}
  \renewcommand{\arraystretch}{1.0}
  \begin{tabular}{llcccccccc}
    \toprule
    \multirow{2}{*}{Method} & \multirow{2}{*}{\shortstack{Codec\\Setting}}
      & \multicolumn{4}{c}{DL3DV}
      & \multicolumn{4}{c}{RE10K} \\
    \cmidrule(lr){3-6}\cmidrule(lr){7-10}
      & & Rate (kB)$\downarrow$ & PSNR$\uparrow$ & SSIM$\uparrow$ & LPIPS$\downarrow$
      & Rate (kB)$\downarrow$ & PSNR$\uparrow$ & SSIM$\uparrow$ & LPIPS$\downarrow$ \\
    \midrule
    DepthSplat$\rightarrow$PNG  & $K=8192$          & 12226.4 & 24.94 & 0.848 & 0.128 & 1719.7 & 27.28 & 0.885 & 0.117 \\
    DepthSplat$\rightarrow$SOGS & Default           & 12037.7 & 24.94 & 0.848 & 0.128 & 1709.2 & 27.28 & 0.885 & 0.116 \\
    DepthSplat$\rightarrow$FCGS & $\lambda=0.0016$ & 12666.8 & 24.93 & 0.847 & 0.129 & 1918.9 & 26.01 & 0.872 & 0.146 \\
    ReSplat$\rightarrow$PNG     & $K=8192$       & 880.8   & 22.75 & 0.843 & 0.172 & 1887.4 & 25.90 & 0.887 & 0.122 \\
    ReSplat$\rightarrow$SOGS    & Default                      & 901.8   & 28.36 & 0.894 & 0.120 & 1887.4 & 29.36 & 0.908 & 0.102 \\
    ReSplat$\rightarrow$FCGS    & $\lambda=0.0016$ & 1457.5  & 28.72 & 0.897 & 0.113 & 2590.0 & 29.16 & 0.905 & 0.109 \\
    \midrule
    \multirow{2}{*}{CodecSplat}
      & $\lambda=64$   & 33.81  & 25.83 & 0.849 & 0.146 & 5.11  & 26.08 & 0.854 & 0.150 \\
      & $\lambda=1024$ & 105.89 & 27.15 & 0.891 & 0.105 & 11.98 & 26.82 & 0.875 & 0.118 \\
      \midrule
    \multirow{2}{*}{\shortstack[l]{CodecSplat\\+ epipolar attention}}
      & $\lambda=64$   & 31.55 & 25.99 & 0.856 & 0.136 & 5.69 & 26.28 & 0.858 & 0.142 \\
      & $\lambda=1024$ & 102.73 & 27.24 & 0.892 & 0.101 & 12.57 & 26.84 & 0.874 & 0.117 \\
    \midrule
    \multirow{2}{*}{\shortstack[l]{CodecSplat\\+ VEMIC}}
      & $\lambda=64$   & 31.94 & 25.97 & 0.856 & 0.136 & 5.78 & 26.26 & 0.858 & 0.141 \\
      & $\lambda=1024$ & 103.49 & 27.21 & 0.892 & 0.102 & 12.63 & 26.84 & 0.873 & 0.117 \\
    \midrule
    \multirow{2}{*}{\shortstack[l]{C$^3$Splat\\(entropy-only)}}
      & $\lambda=64$   & 28.75 & 25.83 & 0.849 & 0.146 & 5.00  & 26.08 & 0.854 & 0.150 \\
      & $\lambda=1024$ & 87.99 & 27.15 & 0.891 & 0.105 & 11.55 & 26.82 & 0.875 & 0.118 \\
    \midrule
    \multirow{2}{*}{\shortstack[l]{C$^3$Splat\\(jointly finetuned)}}
      & $\lambda=64$   & 34.75 & 26.22 & 0.856 & 0.138 & 5.65  & 26.30 & 0.859 & 0.140 \\
      & $\lambda=1024$ & 89.86 & 27.34 & 0.892 & 0.101 & 12.45 & 26.85 & 0.876 & 0.117 \\
    \bottomrule
  \end{tabular}
\end{table*}

\begin{table*}
    \centering
    \small
    \caption{
    Ablation studies on DL3DV at $\lambda=1024$; rates are reported in kB.
    The entropy-only column reports the bitstream rate after entropy-only adaptation, while the remaining columns report performance after rate-distortion joint finetuning.
    Each ablation modifies one component of the full model, with the resulting variant evaluated under both training stages.
    }
    \label{tab:ablations}

    \begin{tabular}{lccccc}
        \toprule
        & \multicolumn{1}{c}{entropy-only}
        & \multicolumn{4}{c}{jointly finetuned} \\
        \cmidrule(lr){2-2}
        \cmidrule(lr){3-6}
        Variant
        & Rate (kB)$\downarrow$
        & Rate (kB)$\downarrow$
        & PSNR$\uparrow$
        & SSIM$\uparrow$
        & LPIPS$\downarrow$ \\
        \midrule

        {C$^3$Splat (full)}
        & 87.99 & 89.86 & 27.34 & 0.892 & 0.101 \\

        Valid-Mask Mean
        & 90.93 & 92.97 & 27.34 & 0.892 & 0.101 \\

        Condition-Only Refinement
        & 92.64 & 94.01 & 27.33 & 0.892 & 0.101 \\

        First Reference Only
        & 95.79 & 99.81 & 27.34 & 0.892 & 0.101 \\

        \bottomrule
    \end{tabular}
\end{table*}

\subsection{Ablation Studies}
\label{sec:ablations}

\paragraph{Component Ablations.}
Table~\ref{tab:ablations} summarizes three component ablations on DL3DV at $\lambda=1024$ that isolate the effects of learned multi-reference aggregation, prior-aware refinement, and causal multi-reference history.

\textbf{(1) Valid-Mask Mean.} Replacing learned aggregation with a uniform average over valid reference projections increases the rate in both training stages, with a 3.3\% increase in the entropy-only setting. This comparison preserves geometric alignment, the reference set, and validity masking while removing learned reliability scores, showing that the aggregation module distinguishes spatially varying reference quality beyond projection validity alone.

\textbf{(2) Condition-Only Refinement.} When the refiner predicts the correction from $G_i$ alone, without access to the base prior parameters $(\mu_{0,i},\rho_{0,i})$, the rate rises in both training stages, with a 5.3\% increase in the entropy-only setting. This result isolates the role of prior awareness: cross-view evidence is more effective when interpreted relative to the mean and scale predicted by the hierarchical prior.

\textbf{(3) First Reference Only.} Using only the first decoded view $\pi_1$ as the reference for each non-anchor view raises the rate in both training stages, with an 8.9\% increase in the entropy-only setting. This comparison isolates the contribution of causal multi-reference history and shows that later views provide complementary information unavailable from a fixed anchor alone.

\begin{figure*}
  \centering
  \includegraphics[width=\textwidth]{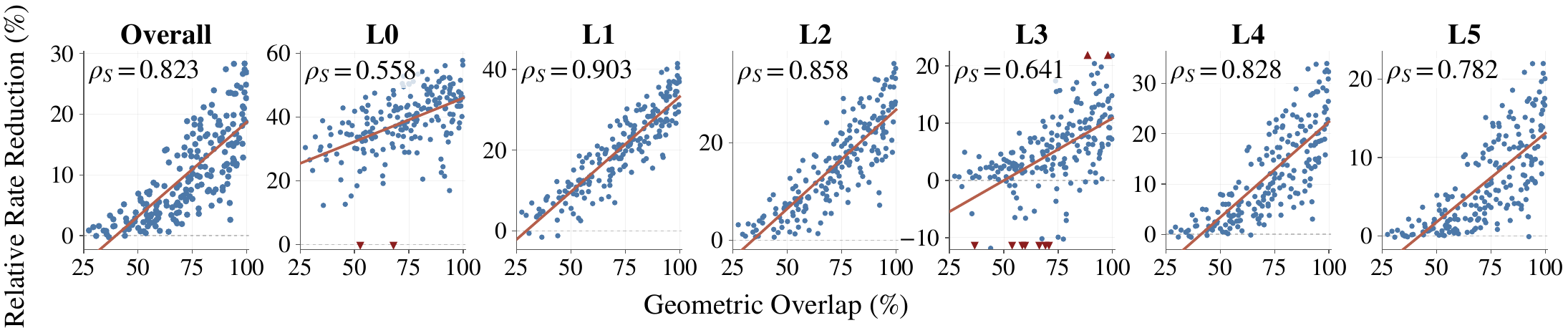}
  \caption{Cross-view redundancy analysis on coded input views from the DL3DV
  test split at $\lambda=1024$. The panels show the overall relative reduction
  in per-view latent bitrate and the corresponding reductions at
  each of the six hierarchical latent levels versus geometric overlap with the
  first reference. Each line is a linear regression fit, and $\rho_S$
  denotes Spearman correlation. Outward-pointing triangles denote samples
  outside the displayed Tukey-fenced ranges.}
  \label{fig:cross_view_redundancy}
\end{figure*}

{\setlength{\intextsep}{5pt}
\begin{figure}[H]
\centering
\includegraphics[width=0.80\linewidth]{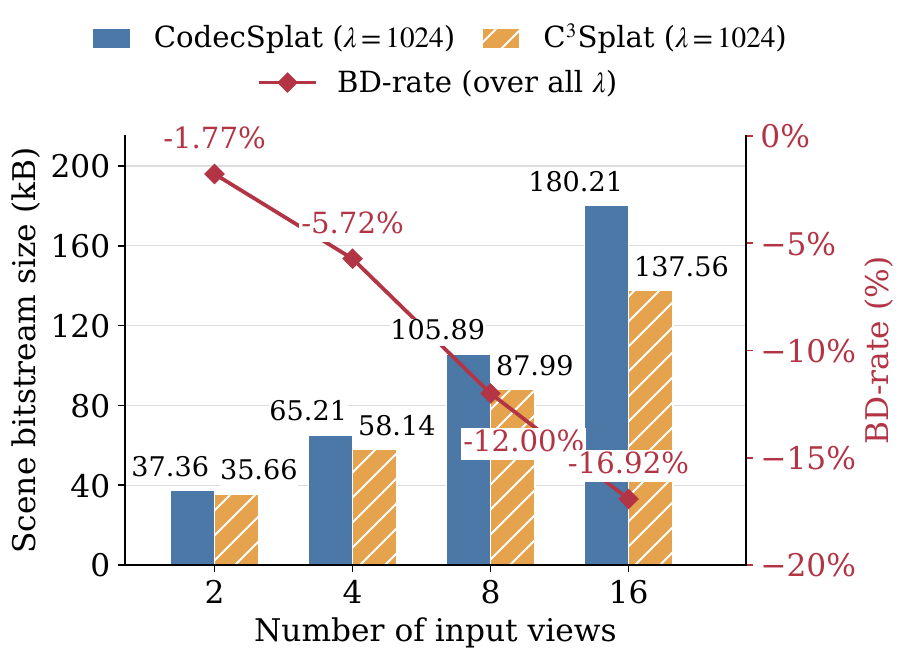}
\caption{Effect of input-view count on DL3DV. Bars show scene bitstream sizes at $\lambda=1024$; the line shows PSNR BD-rate relative to CodecSplat over all seven $\lambda$ values.}
\label{fig:multi_view_rate}
\end{figure}}

\paragraph{View Ordering.}
View order determines the decoded references available to each input view. Table~\ref{tab:view_ordering} compares our medoid + nearest-set rule with temporal forward, temporal reverse, medoid + random, and fully random orderings. All five achieve the same reported PSNR at each listed operating point. Our rule produces the smallest bitstreams, with an overall PSNR BD-rate of $-21.26\%$ relative to CodecSplat. Temporal and random orderings increase bitrate by $0.07\%$--$0.34\%$ and $0.67\%$--$1.31\%$, respectively. The small differences indicate that the gains are robust to view order. Access to multiple decoded references may reduce sensitivity to individual reference choices. Geometry-based ordering provides a modest additional benefit, consistent with the association between geometric overlap and rate reduction in Section~\ref{sec:redundancy_analysis}.
\begin{table*}
  \centering
  \small
  \caption{View-ordering comparison on DL3DV. Entries report scene bitstream size (kB) / PSNR (dB); subscripts indicate the rate increase relative to our ordering at the same $\lambda$. Overall PSNR BD-rate is measured relative to CodecSplat.}
  \label{tab:view_ordering}
  \setlength{\tabcolsep}{4pt}
  \begin{tabular}{lcccc}
    \toprule
    Method / View order & $\lambda=64$ & $\lambda=256$ & $\lambda=1024$ & Overall BD-rate$\downarrow$ \\
    \midrule
    CodecSplat & $33.81/25.83$ & $65.27/26.81$ & $105.89/27.15$ & $0.00\%$ \\
    \midrule
    Temporal forward & $34.77/26.22_{+0.07\%}$ & $62.36/27.06_{+0.20\%}$ & $90.17/27.34_{+0.34\%}$ & $-21.20\%$ \\
    Temporal reverse & $34.86/26.22_{+0.31\%}$ & $62.35/27.06_{+0.17\%}$ & $89.95/27.34_{+0.10\%}$ & $-21.00\%$ \\
    Medoid + random & $34.98/26.22_{+0.67\%}$ & $62.76/27.06_{+0.83\%}$ & $90.64/27.34_{+0.87\%}$ & $-20.72\%$ \\
    Fully random & $35.09/26.22_{+0.98\%}$ & $63.01/27.06_{+1.23\%}$ & $91.04/27.34_{+1.31\%}$ & $-20.48\%$ \\
    Medoid + nearest-set (ours) & $34.75/26.22_{0.00\%}$ & $62.24/27.06_{0.00\%}$ & $89.86/27.34_{0.00\%}$ & $-21.26\%$ \\
    \bottomrule
  \end{tabular}
\end{table*}

\subsection{Analysis of Cross-View Redundancy}
\label{sec:redundancy_analysis}

\paragraph{Effect of Geometric Overlap.}
This analysis tests whether rate reduction grows with the visible content shared with a decoded reference while the quantized symbols and reconstruction path remain fixed. We use the entropy-only model restricted to the first decoded reference $\pi_1$, giving each non-anchor input view a single interpretable reference. At $\lambda=1024$, overlap is the fraction of valid pixels after forward-splatting the reference into the current view, and we compare the two priors on the same quantized symbols of the current view. Figure~\ref{fig:cross_view_redundancy} shows that larger overlap yields larger per-view rate reductions, with positive trends at every latent level. The positive correlations indicate that decoded reference features provide more useful coding context when geometric overlap is greater.

\paragraph{Effect of the Number of Input Views.}
We evaluate the effect of input-view count on compression performance using 2, 4, 8, and 16 views from DL3DV, as shown in Figure~\ref{fig:multi_view_rate}. For each setting, we independently train a CodecSplat baseline and initialize the corresponding entropy-only C$^3$Splat model from its checkpoint. Across all view counts, C$^3$Splat reduces the bitstream size without affecting reconstruction quality. The PSNR BD-rate reductions relative to the corresponding CodecSplat baselines increase from $1.77\%$ for 2 views to $5.72\%$, $12.00\%$, and $16.92\%$ for 4, 8, and 16 views, respectively. As the number of input views increases, more overlapping observations generally become available, providing greater opportunities to exploit cross-view redundancy and leading to larger compression gains. Complete rate–distortion results across all seven $\lambda$ values are provided in Appendix~\ref{app:multiview_entropy}.

\section{Conclusion}
C$^3$Splat exploits cross-view redundancy among feed-forward 3DGS latents through causal entropy modeling. It aligns decoded features using camera geometry, aggregates reliable evidence from previously decoded views, and refines the single-view hierarchical prior with decoder-reproducible conditions. Entropy-only adaptation isolates the probability-modeling gain, while joint rate--distortion finetuning achieves PSNR BD-rates of $-21.26\%$ on DL3DV and $-3.68\%$ on RE10K against CodecSplat. Bitrate reduction also grows with geometric overlap, confirming that cross-view redundancy remains exploitable after multi-view interaction in the reconstruction backbone.

\paragraph{Limitations.}
The causal dependency between views restricts parallel decoding and introduces additional computational overhead from geometric alignment and cross-view entropy modeling. The benefits also depend on the availability of correlated reference views, with smaller gains observed under limited geometric overlap or fewer input views. 

\clearpage
\bibliography{references}
\bibliographystyle{plainnat}

\clearpage
\appendix
\onecolumn
\raggedbottom

\section*{Appendix}

\section{Background on CodecSplat}
\label{app:codecsplat}

\subsection{Gaussian Generation Pipeline}
\label{app:baseline_pipeline}

CodecSplat~\citep{yu2026codecsplat} integrates learned compression into feed-forward Gaussian generation by coding the intermediate representation before explicit 3D Gaussians are constructed. A conventional export-and-compress pipeline first predicts a large, unordered set of primitives and then compresses their heterogeneous attributes. CodecSplat instead exploits the regular two-dimensional feature grids already present inside the reconstruction network: these features carry scene geometry and appearance while retaining image-plane locality. The compressed scene is therefore represented by quantized feature latents and camera metadata, from which a shared decoder generates renderable Gaussians without per-scene optimization. Its coding target is a Gaussian-generation representation, and reconstruction quality is assessed through novel-view rendering rather than input-image reconstruction.

Given posed context images, a DepthSplat-style backbone~\citep{xu2025depthsplat} extracts image and cross-view matching features, predicts encoder-side depth $D_{\mathrm{enc}}$, and combines these cues with depth matching-probability features to obtain the view-aligned Gaussian-generation feature $F_g$. Before compression, a depth-guided refiner exchanges information across context views. For each receiving view, its depth back-projects pixels into 3D; camera transformations then project these points into neighboring views, whose features are bilinearly sampled and averaged over valid projections. Writing the valid-sample aggregate as $A(F,D)$, the pre-codec residual update is
\begin{equation}
\begin{aligned}
A_r(F,D)
&=\operatorname{Avg}_{s\ne r}\!\left[\operatorname{Warp}_{s\rightarrow r}
(F_s;D_r,K_r,T_r,K_s,T_s)\right],\\
F_c
&=F_g+R_{\mathrm{pre}}\!\left(F_g,A(F_g,D_{\mathrm{enc}}),D_{\mathrm{enc}}^{-1}\right).
\end{aligned}
\label{eq:baseline_pre_refinement}
\end{equation}
This interaction makes the representation more geometry-aware and allows overlapping views to share information before coding.

At the decoder, a lightweight depth head predicts a normalized inverse-depth map $S_i\in[0,1]$ from $\hat F_{c,i}$. The transmitted near/far bounds convert it to metric depth:
\begin{equation}
\begin{aligned}
S_i&=\sigma\!\left(\operatorname{DepthHead}(\hat F_{c,i})\right),\\
\hat D_i(p)&=\left[f_i^{-1}+S_i(p)\left(n_i^{-1}-f_i^{-1}\right)\right]^{-1}.
\end{aligned}
\label{eq:baseline_depth_decoding}
\end{equation}
Thus geometry is recovered from decoded features without transmitting the encoder-side depth maps or accessing the original images. Once the reconstructed features and predicted depths are available, a post-codec refiner performs depth-guided multi-view alignment and residual fusion to compensate for compression artifacts. The post-codec update and Gaussian reconstruction are
\begin{equation}
\begin{aligned}
F_{\mathrm{dec}}&=\hat F_c+R_{\mathrm{post}}\!\left(\hat F_c,A(\hat F_c,\hat D),\hat D^{-1}\right),\\
\hat\Theta_i&=\operatorname{GSHead}(F_{\mathrm{dec},i},\hat D_i),\\
\hat{\mathcal G}&=\operatorname{Map}_{2\mathrm D\rightarrow3\mathrm D}
\!\left(\{\hat D_i,\hat\Theta_i,K_i,T_i\}_{i=1}^{N}\right).
\end{aligned}
\label{eq:baseline_gaussian_decoding}
\end{equation}
Here, depth and camera parameters place the Gaussian centers in 3D, while the predicted attributes determine their covariance, opacity, and appearance; the resulting primitives from all context views form the scene representation used for novel-view rendering.

\subsection{Hierarchical Feature Compression}
\label{app:baseline_compression}

Each view's refined feature is passed through a learned analysis transform, quantized into latent symbols $Z_i$, and entropy-coded. The codec uses a hierarchical VAE~\citep{duan2022qhvae}: decoding proceeds from coarse to fine, with already reconstructed coarser latents providing the synthesis state that predicts the next level's probability distribution. A rate-control embedding $e_\lambda$ conditions the transforms and entropy model, allowing one network to cover multiple rate--distortion operating points. Using the notation of Section~\ref{sec:prelim_ff3dgs}, the feature coding path and estimated rate are
\begin{equation}
\begin{aligned}
\widetilde Z_i&=\operatorname{Analysis}(F_{c,i};e_\lambda),\qquad
Z_i=Q(\widetilde Z_i),\\
\hat F_{c,i}&=\operatorname{Synthesis}(Z_i;e_\lambda),\\
\mathcal R&=\sum_{i=1}^{N}\sum_{\ell=0}^{L-1}\sum_u
-\log_2 p_0\!\left(Z_{i,u}^{\ell}\mid h_i^\ell,e_\lambda\right),
\end{aligned}
\label{eq:baseline_feature_coding}
\end{equation}
where $u$ indexes spatial and channel positions, and $h_i^\ell$ summarizes the decoded coarser levels of view $i$. The packed scene bitstream contains one feature stream per view and Deflate-compressed metadata specifying image dimensions, view count, camera intrinsics and extrinsics, and near/far depth bounds. Although the features have undergone multi-view interaction, the baseline entropy prior in Eq.~\ref{eq:hierarchical_prior} is applied independently to each view; it does not condition the current view's coding probabilities on previously decoded views. This distinction motivates the cross-view conditional entropy model developed in C$^3$Splat.

\subsection{Training Objectives}
\label{app:baseline_training}

CodecSplat trains this pipeline in two stages to stabilize learning with a quantized bottleneck. The first stage omits the feature codec and trains Gaussian generation using encoder-side depth and a target-view rendering loss. The second stage initializes from this model, enables the codec and post-codec refiner, and optimizes the codec-related modules while keeping the remaining backbone fixed. Its objective and depth-supervision target are
\begin{equation}
\begin{aligned}
\mathcal L_{\mathrm{codec}}(\lambda)
&=\frac{\lambda}{\lambda_{\max}}
\left[\mathcal D_{\mathrm{render}}+\gamma\lVert S-S_{\mathrm{enc}}\rVert_1\right]
+\beta\mathcal R,\\
S_{\mathrm{enc},i}(p)
&=\frac{D_{\mathrm{enc},i}^{-1}(p)-f_i^{-1}}{n_i^{-1}-f_i^{-1}},
\end{aligned}
\label{eq:baseline_training_objective}
\end{equation}
where $\mathcal R$ is the estimated rate in Eq.~\ref{eq:baseline_feature_coding}. Rendering supervision preserves the information needed for Gaussian reconstruction, depth supervision stabilizes decoded geometry, and the rate term encourages compact latents. Training samples $\lambda\in[16,1024]$; evaluation fixes it to select an operating point and measures scene size from the actual packed bitstream. These are the original CodecSplat training stages, distinct from C$^3$Splat's entropy-only adaptation and joint finetuning.

\section{Architecture and Training Details}
\label{app:architecture}

\subsection{Base Feature Codec}
\label{app:base_codec}

The Gaussian-generation feature entering the codec has 64 channels. Before analysis, its spatial dimensions are padded by boundary replication to multiples of 64; the original dimensions are stored in each view header and used to crop the synthesized feature after decoding. The rate-control value $\lambda$ is embedded by first forming a 256-dimensional sinusoidal code from $\log \lambda/\log 8192$ and then applying a two-layer MLP with GELU nonlinearities, producing a 256-dimensional embedding. The same embedding modulates the analysis, synthesis, and condition-encoder ConvNeXt-AdaLN blocks.

The analysis transform applies non-overlapping convolutional downsampling with factors $(4,2,2,2,2)$ and widths $(192,384,512,512,512)$. Table~\ref{tab:appendix_encoder_stages} lists the exact stage layout. Stored keys are captured before the optional post-key ConvNeXt block and are later consumed by the corresponding latent posterior and conditional prior paths.

\begin{table}[H]
  \centering
  \small
  \caption{Analysis and condition-encoder stage layout. Kernel entries give the spatial kernels of ConvNeXt-AdaLN blocks. The condition encoder uses the same stage layout with independent parameters.}
  \label{tab:appendix_encoder_stages}
  \setlength{\tabcolsep}{3pt}
  \begin{tabular}{ccccc}
    \toprule
    Output stride & Width & Downsample & Pre-key kernels & Key / post-key kernels \\
    \midrule
    4  & 192 & $4\times$ & $7,7,7,7$ & -- / -- \\
    8  & 384 & $2\times$ & $7,7,7$   & enc\_s8 / $7$ \\
    16 & 512 & $2\times$ & $5,5,5$   & enc\_s16 / $7$ \\
    32 & 512 & $2\times$ & $3,3$     & enc\_s32 / $7$ \\
    64 & 512 & $2\times$ & $1,1$     & enc\_s64 / -- \\
    \bottomrule
  \end{tabular}
\end{table}

The synthesis transform starts from a learned 512-channel bias at stride 64 and progressively upsamples with PixelShuffle. Its stage widths are $(512,512,384,256,128)$ before the final $4\times$ upsampling to the 64-channel feature reconstruction. Six latent blocks inject information in coarse-to-fine order at strides $(64,32,16,16,8,8)$, with latent widths $(32,32,64,64,16,16)$. Two distinct latent blocks are used at strides 16 and 8; blocks at the same stride receive the same condition-encoder key but maintain independent hierarchical states, base priors, posterior transforms, and refinement parameters.

\paragraph{Latent block internals.}
Each latent block first applies a ConvNeXt-AdaLN block to the current synthesis state and predicts the base mean and raw-scale tensors with a $1\times1$ prior convolution. Its posterior path processes the matched analysis feature and the current synthesis state separately, concatenates them, applies a $1\times1$ merge convolution and another ConvNeXt-AdaLN block, and finally predicts the latent tensor with a $3\times3$ convolution. After quantization and entropy coding, the decoded latent is projected by a $1\times1$ convolution and added back to the synthesis state, followed by a second ConvNeXt-AdaLN block. The stream-only compression interface stops after the sixth latent stream is emitted. When a complete reference reconstruction is requested, the encoder continues through the remaining synthesis blocks and crops the output to the stored feature size, matching the independent decoder; Appendix~\ref{app:implementation_optimizations} describes this reuse.

\subsection{Geometry-Aligned Reference Aggregation}
\label{app:reference_aggregation}

For each decoded reference, a codec-side depth head predicts the reference depth from the reconstructed feature and the reference near/far bounds. The reference feature is then projected into the current camera frame by depth-softmax splatting with temperature $\tau=1$. The returned auxiliary map has four channels: a binary validity mask, normalized horizontal displacement, normalized vertical displacement, and normalized projected depth. The reliability network concatenates this four-channel map with the 64-channel warped feature, giving 68 input channels. A $3\times3$ convolution maps the input to 64 hidden channels, GELU supplies the nonlinearity, and a $1\times1$ convolution produces one spatial score. This scalar score is shared across feature channels but varies across references and pixels in the current view.

The final scoring convolution is initialized to zero, so the initial validity-masked softmax assigns equal weight to all valid references. Invalid references are masked before normalization. If no reference is valid at a pixel in the current view, the normalized weights and aggregated feature are both exactly zero. The scoring network is shared across all causal view pairs and supports a variable number of causal references without changing its parameter count. Coverage and disagreement statistics are available for training diagnostics and ablations but are disabled by default on the optimized inference path when they are not consumed by probability prediction; they are not concatenated to the condition encoder input.

\subsection{Cross-View Condition Encoder}
\label{app:condition_encoder}

The final C$^3$Splat configuration uses direct aggregation before condition encoding. For each non-anchor input view, all available references are first warped and aggregated into a single 64-channel feature $W_i\in\mathbb{R}^{64\times H\times W}$ aligned to that view; this feature is then encoded exactly once by the condition encoder. The condition encoder duplicates the analysis topology in Table~\ref{tab:appendix_encoder_stages} but has independent parameters. The deployed model uses content-only condition encoding: the four-channel geometric map and the 35-dimensional pairwise camera descriptor are not allocated as condition-encoder input channels. Geometry instead determines the forward splat and the reference scores before condition encoding. The condition encoder produces keys at strides 8, 16, 32, and 64 with widths 384, 512, 512, and 512. The stride-16 key is routed to latent levels 2 and 3, while the stride-8 key is routed to levels 4 and 5. The same rate-control embedding used by the base codec is supplied to every condition-encoder block.

\subsection{Prior-Aware Entropy Refinement}
\label{app:prior_refinement}

Each latent block has its own prior-aware refiner. At level $\ell$, the condition $G_i^\ell$ is concatenated with the base mean and raw-scale tensors $(\mu_{0,i}^\ell,\rho_{0,i}^\ell)$, giving the input widths listed in Table~\ref{tab:appendix_architecture}. A $1\times1$ convolution maps this tensor to 64 hidden channels, GELU supplies the only nonlinearity, and a second $1\times1$ convolution outputs $2z_\ell$ channels. These output channels are split evenly into a mean correction and a raw-scale correction before the coder-aligned quantization in Appendix~\ref{app:mean_scale}. The final model sets the refinement-only option: no separate condition-only prior branch is added. The refiner's last convolution is initialized to zero, making every initial refined distribution identical to the pretrained base prior while allowing each level to learn a different correction.

\begin{table}[H]
  \centering
  \small
  \caption{Hierarchical latent and prior-refinement dimensions. Stride is measured relative to the codec input feature. The refiner input concatenates the condition with the base mean and raw scale.}
  \label{tab:appendix_architecture}
  \setlength{\tabcolsep}{2.5pt}
  \begin{tabular}{cccccc}
    \toprule
    Level $\ell$ & Stride & $z_\ell$ & $G_i^\ell$ & \shortstack{Refiner\\input} & \shortstack{Refiner\\output} \\
    \midrule
    0 & 64 & 32 & 512 & 576 & 64 \\
    1 & 32 & 32 & 512 & 576 & 64 \\
    2 & 16 & 64 & 512 & 640 & 128 \\
    3 & 16 & 64 & 512 & 640 & 128 \\
    4 & 8  & 16 & 384 & 416 & 32 \\
    5 & 8  & 16 & 384 & 416 & 32 \\
    \bottomrule
  \end{tabular}
\end{table}

\subsection{Training Configuration}
\label{app:training_config}

Joint rate--distortion finetuning uses BF16 mixed precision, with autocasting disabled for the condition encoder, prior refiners, and probability-scale construction.

During entropy-only adaptation, the trainable modules are the condition encoder, reference-scoring network, and six prior refiners; the base feature codec and reconstruction path remain frozen. The training pass reuses non-anchor features reconstructed on the fixed lattice across causal contexts. During joint rate--distortion finetuning, the feature codec, codec-side depth head, pre- and post-codec refiners, Gaussian regressor, and Gaussian decoder are also trainable, while the upstream multi-view matching backbone remains frozen.

\section{Entropy Coding and Bitstream Implementation}
\label{app:bitstream}

\label{app:coder}

\subsection{Coder-Aligned Mean--Scale Parameterization}
\label{app:mean_scale}

The learned probability model must be converted into deterministic arithmetic-coding tables. The neural network outputs continuous probability parameters, but both endpoints must construct exactly the same CDF for every discrete symbol. In the continuous mean--scale mode, the refinement's mean correction $c=\operatorname{clip}(\Delta\mu,-16,16)$ is quantized rather than the final mean that includes $\mu_0$. Let $Q_\phi=16$. The value $q=\operatorname{round}(Q_\phi c)$ is first computed and decomposed as
\begin{equation}
\label{eq:mean_phase_decomposition}
k=\left\lfloor\frac{q+Q_\phi/2}{Q_\phi}\right\rfloor,
\qquad
\delta=\frac{q-kQ_\phi}{Q_\phi},
\qquad
r_\phi=q-kQ_\phi+Q_\phi/2.
\end{equation}
Here, $k$ is an integer center shift applied to the canonical integer symbol, $\delta\in\{-8/16,\ldots,7/16\}$ is the fractional mean phase used by the CDF, and $r_\phi\in\{0,\ldots,15\}$ is the phase index. The canonical symbol is $n=\operatorname{round}(z-\mu_0)$; the arithmetic coder receives $n-k$, and the decoder adds $k$ back after decoding. This branch therefore preserves the reconstruction lattice anchored at $\mu_0$. The raw scale parameter is transformed into a positive $\sigma$ by the softplus--exponential mapping and then mapped to a shared scale-table index $r_\sigma$. The final CDF row is selected in scale-major order by $r_\sigma Q_\phi+r_\phi$.

\subsection{Discrete CDF Construction}
\label{app:cdf}

For a given integer symbol $n$, the discrete Gaussian probability mass is
\begin{equation}
\label{eq:gaussian_pmf}
p(n)
=
\Phi
\left(
\frac{n+\frac12-\delta}{\sigma}
\right)
-
\Phi
\left(
\frac{n-\frac12-\delta}{\sigma}
\right),
\end{equation}
where $\Phi(\cdot)$ denotes the standard Gaussian CDF. The zero-phase CDF row directly reuses the original zero-mean coder table. Arithmetic coding requires matching discrete phase and scale indices, not bitwise-identical intermediate floating-point values; nevertheless, any numerical perturbation that crosses a quantization boundary could change the index, so both endpoints use the same condition-construction path.

The shared scale table contains 64 values logarithmically spaced from $0.11$ to $20$. Combining these values with the 16 mean phases gives 1024 CDF rows per latent block. Each row is constructed with a tail-mass target of $10^{-9}$. The zero-phase row retains the original symmetric support, while nonzero phases receive one guard bin at each end before the tail mass is folded into the finite table. The predicted scale is mapped to this shared table before probability evaluation and arithmetic coding, so rate estimation and the deployed coder use the same discrete scale.

\subsection{Causal Encoding and Decoding}
\label{app:causal_coding}

Both endpoints derive the view order solely from the transmitted camera extrinsics. The first view is the camera medoid. At each subsequent step, the remaining view nearest to any selected camera center is chosen, with ties resolved by the original view index. No view order or reference list is transmitted.

The medoid feature uses the independent hierarchical prior. Each subsequent input view uses only completed reference reconstructions: their codec-side depths and camera geometry determine forward splats, the reliability network aggregates the aligned references, and the condition encoder supplies six level-specific prior refinements. The current view enters the history only after its reconstruction is available. Undecoded features and posterior latents of the current view do not enter the decoder-side condition. Eight input views produce 28 causal view pairs at each endpoint.

For each latent level, the encoder first evaluates the base hierarchical prior and the cross-view refinement. It then quantizes the mean correction into $(k,r_\phi)$, maps the scale to $r_\sigma$, and arithmetic-codes the shifted canonical symbol $n-k$ with CDF row $r_\sigma Q_\phi+r_\phi$. The decoder reconstructs the same indices from already decoded quantities, decodes $n-k$, restores $n$, and reconstructs the latent on the original base-prior lattice. Consequently, entropy-only adaptation can change the code length without changing the decoded latent symbols or feature reconstruction.

\subsection{Bitstream Format and Rate Accounting}
\label{app:bitstream_format}

\begin{table}[H]
  \centering
  \small
  \caption{Scene bitstream layout. Length delimiters use the existing CodecSplat variable-length packing routine.}
  \label{tab:appendix_bitstream}
  \setlength{\tabcolsep}{4pt}
  \begin{tabular}{p{0.22\columnwidth}p{0.68\columnwidth}}
    \toprule
    Field & Contents \\
    \midrule
    Scene header & Three-byte big-endian length of the camera payload. \\
    Camera payload & Deflate-compressed NumPy arrays for image shape, view count, intrinsics, extrinsics, near/far bounds, and the GPU geometry backend tag when applicable. \\
    Feature payload & A length-delimited list of per-view streams in causal order $(\pi_1,\ldots,\pi_N)$. \\
    Per-view header & The 32-bit rate-control value $\lambda$ and two 16-bit feature dimensions. \\
    Latent payload & A length-delimited list of six coarse-to-fine arithmetic-coded latent streams. \\
    \bottomrule
  \end{tabular}
\end{table}

Table~\ref{tab:appendix_bitstream} summarizes the scene bitstream layout. The scene rate includes the complete header, camera payload, packing metadata, and all latent streams; model weights are excluded. Original RGB images, predicted depth, reference weights, causal order, and runtime caches are not transmitted. Export uses batch size one. Camera ZIP entries contain write timestamps, so repeatability checks compare the feature payload byte-for-byte and verify the camera contents and total size separately. The implementation measurements in Appendices~\ref{app:parameters}--\ref{app:runtime_protocol} concern entropy-only DL3DV checkpoints and do not replace or recompute the main paper's rate--distortion results.

\subsection{Numerical Consistency and Independent-Decoding Validation}
\label{app:inference_validation}

The current CUDA path keeps FP32 geometry on the GPU. Within each bilinear neighborhood, projected pixel indices are stably sorted and contributions are reduced in fixed source order; the four neighborhood results are then accumulated in their original order. This avoids competing floating-point atomic additions without globally changing the numerical settings of the reconstruction network. CPU and CUDA geometry can nevertheless select different discrete mean-phase or scale-table indices. The GPU camera payload therefore carries a \texttt{cuda\_sorted\_v1} backend tag. The default decoder selects the matching path from this tag, treating untagged historical streams as CPU streams; an explicitly forced, incompatible backend is rejected before entropy decoding. These backend variants should not be mixed without matching decoder support.

The four-method experiment in Appendix~\ref{app:runtime_protocol} checks that the adapted entropy-only models reconstruct Gaussians identical to the official baseline. Implementation ablations additionally compare all eight complete reference features, 48 reconstructed latent tensors, entropy-table indices, and final Gaussian tensors against independent arithmetic decoding. For geometry optimization, all 56 encoder/decoder warp features, masks, and auxiliary maps in the fixed scene are elementwise identical to the uncached implementation.

We further verify three scenes at all seven $\lambda$ values in $\{16,32,64,128,256,512,1024\}$. An encoding process produces the 21 streams. After it exits, a fresh process decodes the stored bitstreams. All 1,008 latent levels reproduce the pre-optimization indices and reconstructed latents, and final Gaussian hashes also match. Feature payloads remain byte-for-byte unchanged by the engineering optimizations. Cache invalidation and precision fallback are tested separately, and the existing structural regression suite passes. These checks cover the stated FP32 software/hardware configuration and 21 cases, not the full DL3DV at all rate points or arbitrary GPU architectures.

\section{Implementation of Cross-View Baselines}
\label{app:baselines}

Both baselines in Table~\ref{tab:main-results} retain CodecSplat's feature codec, six latent levels, and Gaussian reconstruction pipeline, and add causal cross-view entropy conditioning. Views follow Section~\ref{sec:causal}: the first view uses the base prior, and only completed views enter the decoded history $\mathcal H_i$. Conditions are recomputed at both endpoints without transmitting attention maps or history tensors. The implementations below adapt cross-view conditioning to Gaussian-generation features; they do not reproduce complete image codecs.

\subsection{CodecSplat + Epipolar Attention}
\label{app:epipolar}

This baseline replaces depth-based forward splatting with camera-guided epipolar attention~\citep{wodlinger2024ecsic}, retaining C$^3$Splat's reference aggregation, condition encoder, and prior refinement:
\begin{equation}
\begin{aligned}
\{\hat F_{c,j},K_j,T_j\}_{j\in\mathcal H_i},K_i,T_i
&\xrightarrow{\text{epipolar attention}}
\{A_{j\rightarrow i},M_{j\rightarrow i}\}_{j\in\mathcal H_i}
\\
&\xrightarrow{\text{reference aggregation}} A_i
\xrightarrow{\text{condition encoder}} \{G_i^\ell\}_{\ell=0}^{5}.
\end{aligned}
\label{eq:epipolar_path}
\end{equation}

\paragraph{Candidate sampling and attention.}
Decoded 64-channel reference features are pooled to stride 8 and processed by a $3\times3$ convolution with 64 output channels. For each coordinate $u$ in the current view, camera intrinsics and poses define the reference epipolar line
\begin{equation}
\bar x^{\mathsf T}\mathbf F_{j\leftarrow i}\bar u=0,
\label{eq:epipolar_constraint}
\end{equation}
where homogeneous coordinates use normalized image units. We bilinearly sample 32 candidates uniformly along the line's dominant axis over $[0,1]$, masking out-of-image candidates and degenerate lines. Cameras need not be rectified, and no depth is required.

Queries use only sinusoidal coordinate encodings from the current view; keys concatenate layer-normalized reference content with candidate-coordinate encodings, and values use reference content. Kernel-3 one-dimensional convolutions project queries, keys, and values. Four attention heads use 128-dimensional queries and keys and 16-dimensional values per head. Masked softmax over candidates produces a 64-channel output, followed by an output projection, residual linear layer, and $1\times1$ convolution. Features and coverage masks are upsampled by bilinear and nearest-neighbor interpolation, respectively; uncovered locations contribute zero. No undecoded feature of the current view enters attention.

\paragraph{Aggregation and refinement.}
The shared scorer in Appendix~\ref{app:reference_aggregation} receives each attention output and a four-channel auxiliary map containing coverage followed by three zeros. Validity-masked softmax aggregates references into $A_i$; the condition encoder and six prior refiners then follow Appendices~\ref{app:condition_encoder} and~\ref{app:prior_refinement}, using the coder-aligned probabilities of Appendix~\ref{app:coder}.

\subsection{CodecSplat + VEMIC}
\label{app:vemic}

This baseline adapts view-aware entropy conditioning~\citep{jabbireddy2024vemic} directly to each latent level, without feature warping, reference scoring, or a condition encoder. Let $s_i^\ell$ be the decoder-known state after the current block's front residual transform and rate modulation, and $\hat z_j^\ell$ the reconstructed reference latent consumed by synthesis. Then
\begin{equation}
\begin{aligned}
G_i^\ell
&=\operatorname{ViewAttn}_\ell\!\left(
s_i^\ell,\{\hat z_j^\ell\}_{j\in\mathcal H_i}\right),
\\
(\Delta\mu_i^\ell,\Delta\rho_i^\ell)
&=R_\ell\!\left(G_i^\ell,\mu_{0,i}^\ell,\rho_{0,i}^\ell\right).
\end{aligned}
\label{eq:vemic_path}
\end{equation}

\paragraph{Attention and prior refinement.}
Each of the $H_\ell W_\ell$ current-state tokens attends to all $|\mathcal H_i|H_\ell W_\ell$ historical tokens at the same level. Separate width-64 linear projections produce queries, keys, and values, with layer normalization on queries and keys. Multi-head attention uses four width-16 heads, its own input/output projections, and zero dropout. The output is reshaped to a 64-channel condition. There is no spatial downsampling, epipolar mask, positional encoding, view embedding, or camera/depth input to attention.

Each level has an independent refiner
\begin{equation}
R_\ell:
\operatorname{Conv}_{1\times1}(64+2z_\ell\rightarrow64)
\rightarrow\operatorname{GELU}
\rightarrow\operatorname{Conv}_{1\times1}(64\rightarrow2z_\ell),
\label{eq:vemic_refiner}
\end{equation}
where $z_\ell$ follows Table~\ref{tab:appendix_architecture}. Corrections use Appendix~\ref{app:coder}. Modules are independent across levels and shared across views.

\paragraph{Causal history.}
A view enters history only after all six levels are reconstructed. Encoding obtains history tensors by local decoding, and independent decoding rebuilds them from the bitstream. Current queries depend only on decoded coarser levels of the current view and rate-control information; neither future views nor the current undecoded latent is exposed. The original hierarchical coding schedule is retained, without channel slicing or checkerboard coding.

\section{Additional Rate--Distortion Results}
\label{app:complete_rd}

Tables~\ref{tab:appendix_dl3dv_rd} and~\ref{tab:appendix_re10k_rd} report all seven evaluated variable-rate settings. Each entry is the average over the corresponding benchmark test scenes, and $1\,\mathrm{kB}=1000$ bytes. Rates are measured from complete arithmetic bitstreams rather than entropy estimates. The entropy-only models preserve CodecSplat's decoded symbols and therefore have identical reconstruction metrics.

\subsection{Complete Results on DL3DV}
\label{app:rd_dl3dv}

\begin{table}[H]
  \centering
  \small
  \caption{Complete rate--distortion results on DL3DV.}
  \label{tab:appendix_dl3dv_rd}
  \setlength{\tabcolsep}{2pt}
  \begin{tabular}{lccccc}
    \toprule
    Method & $\lambda$ & Rate (kB)$\downarrow$ & PSNR$\uparrow$ & SSIM$\uparrow$ & LPIPS$\downarrow$ \\
    \midrule
    \multirow{7}{*}{CodecSplat}
      & 16   & 15.99 & 24.21 & 0.793 & 0.225 \\
      & 32   & 23.12 & 25.14 & 0.821 & 0.177 \\
      & 64   & 33.81 & 25.83 & 0.849 & 0.146 \\
      & 128  & 48.43 & 26.40 & 0.867 & 0.127 \\
      & 256  & 65.27 & 26.81 & 0.881 & 0.115 \\
      & 512  & 88.27 & 27.04 & 0.887 & 0.107 \\
      & 1024 & 105.89 & 27.15 & 0.891 & 0.105 \\
    \midrule
    \multirow{7}{*}{\shortstack{C$^3$Splat\\(entropy-only)}}
      & 16   & 14.65 & 24.21 & 0.793 & 0.225 \\
      & 32   & 20.83 & 25.14 & 0.821 & 0.177 \\
      & 64   & 28.75 & 25.83 & 0.849 & 0.146 \\
      & 128  & 41.79 & 26.40 & 0.867 & 0.127 \\
      & 256  & 57.24 & 26.81 & 0.881 & 0.115 \\
      & 512  & 74.92 & 27.04 & 0.887 & 0.107 \\
      & 1024 & 87.99 & 27.15 & 0.891 & 0.105 \\
    \midrule
    \multirow{7}{*}{\shortstack{C$^3$Splat\\(jointly finetuned)}}
      & 16   & 16.63 & 24.78 & 0.809 & 0.199 \\
      & 32   & 23.17 & 25.59 & 0.835 & 0.164 \\
      & 64   & 34.75 & 26.22 & 0.856 & 0.138 \\
      & 128  & 47.79 & 26.75 & 0.869 & 0.120 \\
      & 256  & 62.24 & 27.06 & 0.881 & 0.110 \\
      & 512  & 79.92 & 27.24 & 0.889 & 0.104 \\
      & 1024 & 89.86 & 27.34 & 0.892 & 0.101 \\
    \bottomrule
  \end{tabular}
\end{table}

\subsection{Complete Results on RealEstate10K}
\label{app:rd_re10k}

\begin{table}[H]
  \centering
  \small
  \caption{Complete rate--distortion results on RE10K.}
  \label{tab:appendix_re10k_rd}
  \setlength{\tabcolsep}{2pt}
  \begin{tabular}{lccccc}
    \toprule
    Method & $\lambda$ & Rate (kB)$\downarrow$ & PSNR$\uparrow$ & SSIM$\uparrow$ & LPIPS$\downarrow$ \\
    \midrule
    \multirow{7}{*}{CodecSplat}
      & 16   & 3.11  & 24.86 & 0.808 & 0.218 \\
      & 32   & 3.92  & 25.52 & 0.835 & 0.179 \\
      & 64   & 5.11  & 26.08 & 0.854 & 0.150 \\
      & 128  & 6.55  & 26.40 & 0.864 & 0.133 \\
      & 256  & 8.26  & 26.66 & 0.870 & 0.124 \\
      & 512  & 10.14 & 26.76 & 0.873 & 0.120 \\
      & 1024 & 11.98 & 26.82 & 0.875 & 0.118 \\
    \midrule
    \multirow{7}{*}{\shortstack{C$^3$Splat\\(entropy-only)}}
      & 16   & 3.04  & 24.86 & 0.808 & 0.218 \\
      & 32   & 3.83  & 25.52 & 0.835 & 0.179 \\
      & 64   & 5.00  & 26.08 & 0.854 & 0.150 \\
      & 128  & 6.39  & 26.40 & 0.864 & 0.133 \\
      & 256  & 8.05  & 26.66 & 0.870 & 0.124 \\
      & 512  & 9.84  & 26.76 & 0.873 & 0.120 \\
      & 1024 & 11.55 & 26.82 & 0.875 & 0.118 \\
    \midrule
    \multirow{7}{*}{\shortstack{C$^3$Splat\\(jointly finetuned)}}
      & 16   & 3.45  & 25.24 & 0.822 & 0.196 \\
      & 32   & 4.36  & 25.82 & 0.844 & 0.163 \\
      & 64   & 5.65  & 26.30 & 0.859 & 0.140 \\
      & 128  & 7.17  & 26.57 & 0.868 & 0.128 \\
      & 256  & 8.92  & 26.72 & 0.872 & 0.122 \\
      & 512  & 10.75 & 26.82 & 0.875 & 0.118 \\
      & 1024 & 12.45 & 26.85 & 0.876 & 0.117 \\
    \bottomrule
  \end{tabular}
\end{table}

\clearpage
\subsection{Rate--Distortion Results Across Input-View Counts}
\label{app:multiview_entropy}

Table~\ref{tab:appendix_multiview_entropy} provides the complete seven-point results for the 2-, 4-, 8-, and 16-view DL3DV comparisons in Figure~\ref{fig:multi_view_rate}. Within each view-count setting, entropy-only C$^3$Splat preserves CodecSplat's quantized symbols and reconstruction path, so the two methods share the reported PSNR, SSIM, and LPIPS values. We therefore list reconstruction metrics once and compare the average complete scene bitstream sizes $R_0$ and $R_{\mathrm{C^3}}$, including camera metadata and all view streams, with $1\,\mathrm{kB}=1000$ bytes. The saving is $100(1-R_{\mathrm{C^3}}/R_0)\%$, calculated from the tabulated rates. These are entropy-only rate--distortion measurements, separate from the jointly finetuned deployment benchmark in Appendix~\ref{app:deployment}.

\begin{table}[H]
  \centering
  \small
  \caption{Entropy-only compression on DL3DV across input-view counts. Reconstruction metrics are shared by CodecSplat and C$^3$Splat within each row. $R_0$ and $R_{\mathrm{C^3}}$ are their respective scene bitstream sizes in kB; positive saving indicates fewer bits at identical reconstruction quality.}
  \label{tab:appendix_multiview_entropy}
  \setlength{\tabcolsep}{4pt}
  \begin{tabular}{ccrrrrrr}
    \toprule
    Views & $\lambda$ & PSNR$\uparrow$ & SSIM$\uparrow$ & LPIPS$\downarrow$ & $R_0\downarrow$ & $R_{\mathrm{C^3}}\downarrow$ & Saving (\%)$\uparrow$ \\
    \midrule
    \multirow{7}{*}{2} & 16 & 24.29 & 0.791 & 0.190 & 11.54 & 11.53 & 0.09 \\
     & 32 & 24.66 & 0.808 & 0.166 & 15.97 & 15.77 & 1.25 \\
     & 64 & 24.91 & 0.818 & 0.153 & 21.26 & 20.68 & 2.73 \\
     & 128 & 25.01 & 0.823 & 0.146 & 27.25 & 26.15 & 4.04 \\
     & 256 & 25.07 & 0.826 & 0.143 & 31.72 & 30.28 & 4.54 \\
     & 512 & 25.09 & 0.827 & 0.142 & 35.07 & 33.47 & 4.56 \\
     & 1024 & 25.10 & 0.827 & 0.141 & 37.36 & 35.66 & 4.55 \\
    \midrule
    \multirow{7}{*}{4} & 16 & 25.87 & 0.834 & 0.169 & 13.10 & 12.75 & 2.67 \\
     & 32 & 26.59 & 0.858 & 0.137 & 18.25 & 17.51 & 4.05 \\
     & 64 & 27.13 & 0.874 & 0.118 & 25.23 & 23.76 & 5.83 \\
     & 128 & 27.57 & 0.885 & 0.105 & 35.12 & 32.30 & 8.03 \\
     & 256 & 27.84 & 0.892 & 0.098 & 46.76 & 42.18 & 9.79 \\
     & 512 & 27.96 & 0.895 & 0.094 & 57.66 & 51.50 & 10.68 \\
     & 1024 & 28.01 & 0.897 & 0.093 & 65.21 & 58.14 & 10.84 \\
    \midrule
    \multirow{7}{*}{8} & 16 & 24.21 & 0.793 & 0.225 & 15.99 & 14.65 & 8.38 \\
     & 32 & 25.14 & 0.821 & 0.177 & 23.12 & 20.83 & 9.90 \\
     & 64 & 25.83 & 0.849 & 0.146 & 33.81 & 28.75 & 14.97 \\
     & 128 & 26.40 & 0.867 & 0.127 & 48.43 & 41.79 & 13.71 \\
     & 256 & 26.81 & 0.881 & 0.115 & 65.27 & 57.24 & 12.30 \\
     & 512 & 27.04 & 0.887 & 0.107 & 88.27 & 74.92 & 15.12 \\
     & 1024 & 27.15 & 0.891 & 0.105 & 105.89 & 87.99 & 16.90 \\
    \midrule
    \multirow{7}{*}{16} & 16 & 22.66 & 0.731 & 0.287 & 20.14 & 18.12 & 10.03 \\
     & 32 & 23.67 & 0.781 & 0.224 & 30.11 & 26.21 & 12.95 \\
     & 64 & 24.51 & 0.817 & 0.180 & 43.42 & 37.85 & 12.83 \\
     & 128 & 25.13 & 0.842 & 0.151 & 74.02 & 53.81 & 27.30 \\
     & 256 & 25.58 & 0.860 & 0.132 & 95.98 & 75.70 & 21.13 \\
     & 512 & 25.90 & 0.871 & 0.120 & 134.03 & 104.17 & 22.28 \\
     & 1024 & 26.10 & 0.878 & 0.113 & 180.21 & 137.56 & 23.67 \\
    \bottomrule
  \end{tabular}
\end{table}

Across all seven operating points, PSNR BD-rates relative to CodecSplat are $-1.77\%$, $-5.72\%$, $-12.00\%$, and $-16.92\%$ for 2, 4, 8, and 16 views, respectively. At $\lambda=1024$, the corresponding scene-rate savings are 4.55\%, 10.84\%, 16.90\%, and 23.67\%. This increasing benefit is consistent with additional views providing more cross-view coding context; reconstruction quality across different view-count settings is not held fixed.

\section{Computational Complexity and Deployment}
\label{app:complexity_deployment}

\subsection{Complexity Analysis}
\label{sec:complexity}

Let $N$ be the number of input views and let $\mathcal C_{\mathrm{align}}$, $\mathcal C_{\mathrm{cond}}$, and $\mathcal C_{\mathrm{refine}}^\ell$ denote the costs of processing one reference, encoding one aggregated condition, and refining latent level $\ell$. Since input view $\pi_t$ uses $t-1$ references, the additional scene-level computation is
\begin{equation}
\Delta\mathcal C
=\frac{N(N-1)}{2}\mathcal C_{\mathrm{align}}
+(N-1)\left(\mathcal C_{\mathrm{cond}}+\sum_{\ell=0}^{L-1}\mathcal C_{\mathrm{refine}}^\ell\right).
\label{eq:complexity}
\end{equation}
For an $H\times W$ feature map with $C$ channels, alignment over the full causal history requires $\mathcal O(N^2HWC)$ work. Aggregating before condition encoding evaluates $E_c$ once per non-anchor view, reducing its cost from $\mathcal O(N^2\mathcal C_{\mathrm{cond}})$ to $\mathcal O(N\mathcal C_{\mathrm{cond}})$. The parameter count is independent of $N$. Cross-view conditioning requires $\mathcal O(NHWC)$ peak reference workspace and introduces no additional bitstream side information. Appendix~\ref{app:deployment} reports measured encoding and decoding time and peak allocated GPU memory across input-view counts.

\subsection{Model Parameter Counts}
\label{app:parameters}

We compare the official DL3DV CodecSplat model with the 20,000-step entropy-only C$^3$Splat checkpoint to measure the parameter overhead of cross-view probability modeling. The original backbone and reconstruction parameters match the official weights.

\begin{table}[H]
  \centering
  \small
  \caption{Parameter counts of the instantiated encoder, including frozen backbone, feature codec, depth, and Gaussian reconstruction modules. CDF buffers, parameter-free rendering, and evaluation networks are excluded. Added parameters are identified by name and shape relative to CodecSplat.}
  \label{tab:appendix_parameters}
  \begin{tabular}{lrr}
    \toprule
    Method & Total parameters & Added parameters \\
    \midrule
    CodecSplat & 185,769,861 & 0 \\
    C$^3$Splat & 205,610,118 & 19,840,257 \\
    \bottomrule
  \end{tabular}
\end{table}

C$^3$Splat adds 19,562,560 parameters in the condition encoder, 39,297 in reference scoring, and 238,400 in the prior refiners.

\subsection{Implementation Optimizations}
\label{app:implementation_optimizations}

\paragraph{Reconstruction reuse at the encoder.}
Future conditions require decoder-equivalent reconstructed features, but this does not require repeating an entire arithmetic decode. After emitting the latent streams, the optimized encoder retains its canonical decoded state and executes the remaining synthesis tail to obtain the complete feature reconstruction. For the validated FP32 canonical-integer, continuous-mean--scale configuration, this replaces eight additional local VAE decodes per scene. The independent decoder still reads and decodes every real latent stream. Other precision configurations retain the original local-decode path. Section~\ref{app:inference_validation} reports direct checks of the reused features against independent arithmetic decoding.

\paragraph{Caching and diagnostic work.}
The host cache stores fixed CDF, length, and offset lists; symbols and indices are regenerated on each call. Table updates, checkpoint loading, device changes, and buffer changes invalidate it. Geometry caches retain the image grid, source world coordinates, and inverse camera transforms for the coded views only within a single scene encode or decode. For eight views, source backprojections decrease from 28 to 7 and camera inverse evaluations within splatting from 56 to 7; the cache occupies approximately 13.13\,MiB of tensor storage. The optimized direct-aggregation path also skips unused coverage, disagreement, attention-entropy, and camera-vector calculations, including their scalar synchronizations. Validity masks, four-channel geometric maps, and all probability-prediction modules are retained.

\subsection{Runtime Protocol and Efficiency Analysis}
\label{app:runtime_protocol}

We use the official CodecSplat model and 20,000-step entropy-only checkpoints for the cross-view variants. We measure one fixed DL3DV scene with eight context views at indices $\{0,11,14,20,23,31,37,39\}$, resolution $256\times448$, and $\lambda=256$, using FP32 on one RTX 4090. Each configuration receives one warm-up and five timed repetitions, summarized by the median, with CUDA synchronization at timing boundaries. Data loading, model loading, CDF initialization, disk writes, and target rendering are excluded; decoding includes Gaussian reconstruction. The GPU is shared with existing workloads, so these single-scene engineering measurements do not establish dataset-wide speed rankings.

\begin{table}[H]
  \centering
  \small
  \caption{Single-batch comparison before the additional engineering optimizations described in Appendix~\ref{app:implementation_optimizations}. Encoding includes image-feature extraction; total time is the median of the per-run full pipeline. C$^3$Splat here uses the basic fixed-order GPU splat implementation.}
  \label{tab:appendix_runtime_baselines}
  \begin{tabular}{lrrr}
    \toprule
    Method & Encoding (s) & Decoding (s) & Total (s) \\
    \midrule
    CodecSplat & 0.473 & 0.318 & 0.793 \\
    C$^3$Splat, basic GPU & 1.684 & 0.896 & 2.574 \\
    CodecSplat + VEMIC & 1.450 & 0.701 & 2.155 \\
    CodecSplat + Epipolar Attention & 1.651 & 0.870 & 2.515 \\
    \bottomrule
  \end{tabular}
\end{table}

Table~\ref{tab:appendix_runtime_baselines} uses one common measurement batch and predates four implementation optimizations: host-side CDF caching, encoder reconstruction reuse, scene-local geometry caching, and removal of unused diagnostic work. Table~\ref{tab:appendix_inference_ablations} reports their gains in separate paired ablations rather than replacing one row with a later measurement from a different batch.

\begin{table}[H]
  \centering
  \small
  \caption{Paired GPU implementation ablations. All times start from already extracted features and therefore exclude image-feature extraction. Each panel is a separate same-process, rotating-order experiment; medians are computed independently for each column.}
  \label{tab:appendix_inference_ablations}
  \begin{tabular}{lrrr}
    \toprule
    Configuration & Encoding (s) & Decoding (s) & Total (s) \\
    \midrule
    \multicolumn{4}{l}{(a) CDF caching and encoder reconstruction reuse} \\
    Basic GPU path & 1.7368 & 0.9856 & 2.7292 \\
    CDF cache only & 1.4274 & 0.8295 & 2.2660 \\
    Reconstruction reuse only & 1.0534 & 0.9825 & 2.0336 \\
    Both & 0.9058 & 0.8313 & 1.7389 \\
    \midrule
    \multicolumn{4}{l}{(b) Further geometry caching and diagnostic reduction} \\
    Previous optimized path & 0.9060 & 0.8368 & 1.7637 \\
    Geometry cache only & 0.8686 & 0.7949 & 1.6638 \\
    Diagnostic reduction only & 0.8687 & 0.7852 & 1.6569 \\
    Both (current default) & 0.8249 & 0.7496 & 1.5754 \\
    \bottomrule
  \end{tabular}
\end{table}

Within panel (a), the combined changes accelerate encoding by $1.92\times$ and total coding by $1.57\times$. Panel (b) keeps both changes enabled and reduces total coding time by a further 10.7\%, or $1.12\times$. These gains do not require retraining or additional learned parameters. Because the panels were recorded in separate batches, their ratios are not multiplied into an unmeasured aggregate speedup. Caching also preserves all 28 reference pairs; it does not change the quadratic alignment dependence in Appendix~\ref{sec:complexity}.

\subsection{Deployment Across Input-View Counts}
\label{app:deployment}

We evaluate the deployed codec with the official DL3DV CodecSplat weights and the jointly finetuned C$^3$Splat checkpoint used for the main results. Encoding takes posed context images, extracts Gaussian-generation features, and produces the complete scene bitstream. A separate decoding process loads the same model and reconstructs Gaussians using only that bitstream, without retaining input images or encoder intermediates. Both methods use fixed entropy-table host caching. C$^3$Splat additionally uses the GPU geometry path, encoder-side reconstruction reuse, scene-local geometry caching, and disabled non-predictive diagnostics described in Appendices~\ref{app:inference_validation} and~\ref{app:implementation_optimizations}; all causal references and probability-prediction modules remain active.

The benchmark uses a fixed subset of DL3DV scenes at $256\times448$ resolution and $\lambda=256$. For each scene, $N\in\{2,4,8,16\}$ context views are uniformly sampled within the official context-view temporal window, with identical indices for both methods. The same eight-view-trained weights are used at every $N$. For each $N$, we time both methods sequentially on the same RTX 4090, using FP32 with autocast disabled and four CPU threads. Each scene receives two warm-up runs and five timed repetitions. We report the mean of the scene-wise median times, using CUDA-synchronized wall time to include both GPU computation and CPU entropy coding. Encoding includes image feature extraction, and decoding includes depth prediction, post-codec refinement, and Gaussian construction. Model loading, CDF initialization, data loading, disk I/O, and target-view rendering are excluded.

Peak allocated GPU memory is measured separately from timing using \texttt{torch.cuda.max\_memory\_allocated()}, after resetting peak statistics for each scene. It includes the resident model, stage inputs, intermediate tensors, and outputs; the decoder retains the full model rather than removing encoder-only modules. Table~\ref{tab:deployment_multiview} reports the maximum across the evaluated scenes, with $1\,\mathrm{GiB}=2^{30}$ bytes. For each method and view count, the first scene is checked for matching feature payloads and reconstructed Gaussians with the engineering optimizations enabled and disabled, and a fresh decoding process verifies the same Gaussian hash. Repeated measurements also preserve the corresponding payload or Gaussian hashes.

\begin{table}[H]
  \centering
  \small
  \caption{Deployed encoding and decoding on DL3DV with variable input-view count. Times are in seconds per scene; memory is peak allocated GPU memory in GiB. Encoding maps images to a real bitstream, and decoding independently maps that bitstream to Gaussians.}
  \label{tab:deployment_multiview}
  \setlength{\tabcolsep}{5pt}
  \begin{tabular}{clrrrrr}
    \toprule
    & & \multicolumn{3}{c}{Time (s)} & \multicolumn{2}{c}{Peak memory (GiB)} \\
    \cmidrule(lr){3-5}\cmidrule(lr){6-7}
    Views & Method & Encode & Decode & Total & Encode & Decode \\
    \midrule
    \multirow{2}{*}{2} & CodecSplat & 0.143 & 0.093 & 0.236 & 1.280 & 1.124 \\
    & C$^3$Splat & 0.226 & 0.165 & 0.391 & 1.359 & 1.206 \\
    \midrule
    \multirow{2}{*}{4} & CodecSplat & 0.265 & 0.184 & 0.450 & 2.686 & 1.383 \\
    & C$^3$Splat & 0.454 & 0.364 & 0.818 & 2.764 & 1.462 \\
    \midrule
    \multirow{2}{*}{8} & CodecSplat & 0.507 & 0.361 & 0.867 & 4.647 & 2.071 \\
    & C$^3$Splat & 1.018 & 0.806 & 1.823 & 4.727 & 2.149 \\
    \midrule
    \multirow{2}{*}{16} & CodecSplat & 1.002 & 0.693 & 1.695 & 8.575 & 3.419 \\
    & C$^3$Splat & 2.282 & 1.927 & 4.209 & 8.655 & 3.498 \\
    \bottomrule
  \end{tabular}
\end{table}

C$^3$Splat incurs additional computation for constructing causal cross-view conditions at both endpoints. The number of causal view pairs per endpoint grows from 1 to 6, 28, and 120 as $N$ increases, consistent with the alignment cost in Appendix~\ref{sec:complexity}. Peak allocated GPU memory stays close to CodecSplat across the evaluated view counts.

\end{document}

%% file: math_commands.tex
\usepackage{amsmath,amsfonts,bm}

\def\eqref#1{equation~\ref{#1}}

\def\1{\bm{1}}

\DeclareMathAlphabet{\mathsfit}{\encodingdefault}{\sfdefault}{m}{sl}
\SetMathAlphabet{\mathsfit}{bold}{\encodingdefault}{\sfdefault}{bx}{n}

